\documentclass[11pt,a4paper]{article}

\usepackage[left=46pt,right=46pt,top=70pt,bottom=58pt]{geometry}
\usepackage[T1]{fontenc}
\usepackage{mathpazo,natbib,needspace,titlesec}

\usepackage{multirow}
\usepackage{caption}
\usepackage{wrapfig}
\usepackage{subcaption}
\usepackage{colortbl}
\usepackage{amsmath,amssymb}
\usepackage{booktabs,tabularx}
\usepackage{graphicx}
\usepackage{microtype}
\usepackage{xcolor}
\usepackage{algorithm}
\usepackage{algpseudocode}
\usepackage{tikz}
\usetikzlibrary{shapes.geometric}
\usepackage{hyperref}
\usepackage{titletoc}
\usepackage{url}
\usepackage[capitalise,noabbrev]{cleveref}

\graphicspath{{figures/}}
\definecolor{LinkOrange}{HTML}{D97706}

\hypersetup{
  pdftitle={The Shape of Speculation: Efficient Draft Topology for Speculative Jacobi Decoding in Autoregressive Image Generation},
  pdfauthor={Yuhai Li, Qianqian Xu, Shilong Bao, Boyu Han, Feiran Li, Qingming Huang},
    colorlinks=true,
    citecolor=LinkOrange, 
    linkcolor=LinkOrange,  
    urlcolor=black,
}

\title{The Shape of Speculation: Efficient Draft Topology for\\Speculative Jacobi Decoding in Autoregressive Image Generation}
\author{Yuhai Li\textsuperscript{1}\quad Qianqian Xu\textsuperscript{2,3}\quad Shilong Bao\textsuperscript{2}\\Boyu Han\textsuperscript{2}\quad Feiran Li\textsuperscript{4}\quad Qingming Huang\textsuperscript{1,2}}
\newcommand{\affiliationlines}{
\textsuperscript{1} School of Computer Science and Technology, University of Chinese Academy of Sciences\par
\textsuperscript{2} State Key Laboratory of AI Safety, Institute of Computing Technology, Chinese Academy of Sciences\par
\textsuperscript{3} Beijing Academy of Artificial Intelligence\par
\textsuperscript{4} Institute of Information Engineering, Chinese Academy of Sciences}

\makeatletter
\newcommand{\oursrowbg}{%
  \rlap{\color{blue!9}%
    \rule[-\dp\@arstrutbox]{\linewidth}%
    {\dimexpr\ht\@arstrutbox+\dp\@arstrutbox\relax}}%
}
\makeatother

\usepackage{capt-of}      
\usepackage{colortbl}     
\usepackage{tabularx}     
\usepackage{mdframed}     
\usepackage[most]{tcolorbox}  

\definecolor{RQBlue}{HTML}{526D9A}
\definecolor{RQBg}{HTML}{F3F6FB}
\definecolor{RQBorder}{HTML}{6F7F99}
\definecolor{RQPurple}{HTML}{9569B0}
\definecolor{RQPurpleBg}{HTML}{F4EFF7}

\newtcolorbox{experimentcallout}[1]{%
  enhanced,
  colback=RQPurpleBg,
  colframe=RQPurpleBg,
  boxrule=0pt,
  arc=1.2mm,
  left=24mm,
  right=4mm,
  top=1.2mm,
  bottom=1.2mm,
  before skip=2pt,
  after skip=3pt,
  fontupper=\normalfont\itshape\normalsize,
  before upper={\raggedright\setlength{\parskip}{0pt}
    \setlength{\parindent}{0pt}},
  overlay={
    \node[
      anchor=west,
      fill=RQPurple,
      rounded corners=1mm,
      minimum width=22mm,
      minimum height=6mm,
      align=center,
      inner xsep=4mm,
      inner ysep=0.8mm,
      text=white,
      font=\normalfont\bfseries\normalsize
    ] at ([xshift=1mm]frame.west) {#1};
  },
}

\newcounter{researchquestion}

\newcommand{\researchquestion}[1]{%
  \stepcounter{researchquestion}%
  \begin{experimentcallout}{RQ\arabic{researchquestion}}
    \raggedright #1
  \end{experimentcallout}%
}
\newenvironment{experimentfindings}{%
  \begin{mdframed}[hidealllines=true,leftline=true,linewidth=2pt,
    linecolor=black!50,backgroundcolor=black!7,
    innerleftmargin=5pt,innerrightmargin=5pt,
    innertopmargin=4pt,innerbottommargin=4pt,skipabove=7pt,skipbelow=7pt]
  \noindent\textbf{Findings.}\enspace\ignorespaces
}{\end{mdframed}}

\makeatother

\definecolor{TitleText}{HTML}{29251F}
\titleformat{\section}{\normalfont\Large\bfseries}{}{0pt}{}
\titleformat{\subsection}{\normalfont\large\bfseries}{}{0pt}{}
\titleformat{\subsubsection}{\normalfont\normalsize\bfseries}{}{0pt}{}
\titlespacing*{\section}{0pt}{17pt plus 3pt minus 2pt}{5pt}
\titlespacing*{\subsection}{0pt}{12pt plus 2pt minus 1pt}{4pt}
\titlespacing*{\subsubsection}{0pt}{9pt plus 2pt minus 1pt}{3pt}
\hypersetup{urlcolor=black,linktoc=all}
\AtBeginDocument{\raggedbottom
  \setlength{\abovedisplayskip}{7pt plus 2pt minus 3pt}
  \setlength{\belowdisplayskip}{7pt plus 2pt minus 3pt}
  \setlength{\abovedisplayshortskip}{2pt plus 1pt}
  \setlength{\belowdisplayshortskip}{4pt plus 1pt minus 2pt}
  \setlength{\jot}{3pt}}
\makeatletter
\renewcommand{\maketitle}{%
  {\LARGE\bfseries\color{black}\hyphenpenalty=10000\relax\@title\par}
  \vspace{7pt}
  {\normalsize\color{TitleText}\@author\par}
  \begin{tcolorbox}[enhanced,frame hidden,interior hidden,boxrule=.45pt,left=9pt,right=9pt,top=8pt,bottom=8pt,before skip=10pt,after skip=2pt]
    \small\setlength{\parskip}{2pt}\affiliationlines
  \end{tcolorbox}}
\makeatother
\renewenvironment{abstract}
 {\begin{tcolorbox}[enhanced,breakable,interior hidden,frame hidden,coltext=black,boxrule=0pt,left=13pt,right=13pt,top=8pt,bottom=10pt,before skip=11pt,after skip=15pt]
  \begin{center}\large\bfseries Abstract\end{center}\smallskip}
 {\end{tcolorbox}}

\begin{document}
\maketitle

\begin{abstract}
  Speculative Jacobi Decoding (SJD) has recently emerged as an efficient way to accelerate autoregressive image generation by refining multiple tokens in parallel. Recent multi-candidate extensions further improve SJD by introducing alternative continuations, yet their efficiency depends critically on how auxiliary candidates are organized. We argue that existing multi-candidate SJD strategies treat additional speculation as uniformly beneficial, overlooking that the contribution of candidate expansions varies substantially along the Jacobi trajectory. To address this issue, we propose FlexJacobi, a training-free framework that rethinks draft topology construction from the perspective of speculative candidate efficiency. Instead of treating all candidate expansions equally, FlexJacobi devises Verification-aware Topology Shaping (VTS), which derives candidate priorities from current draft distributions and distributes a fixed auxiliary-node budget across the Jacobi trajectory to favor more promising continuation slots. To further improve the effectiveness of these continuations, Context-guided Hybrid Drafting (CHD) is further proposed, which exploits predictive-context consistency with previously generated visual tokens to select continuation entry tokens, while reusing cached draft distributions for the continuation tails. Comprehensive experiments show that FlexJacobi consistently improves decoding efficiency while maintaining competitive generation quality, matching or surpassing SJD-PAC with only $22\%$ of its auxiliary nodes.

\end{abstract}

\section{Introduction}
\label{sec:introduction}
Autoregressive (AR) models have become a powerful paradigm for text-to-image generation by modeling visual tokens through next-token prediction\citep{ramesh2021dalle, liu2024luminamgpt,chen2025januspro}. Despite their strong generation capability, inference remains inherently sequential: each visual token requires a separate forward pass conditioned on preceding tokens. For high-resolution generation, this leads to hundreds or even thousands of forward steps and substantial decoding latency. Speculative Jacobi Decoding (SJD)~\citep{teng2025sjd} reduces this bottleneck by refining multiple tentative tokens in parallel and reusing previous target-model predictions as draft distributions.

\begin{figure}[t]
    \centering
        \centering
    \includegraphics[width=\linewidth]{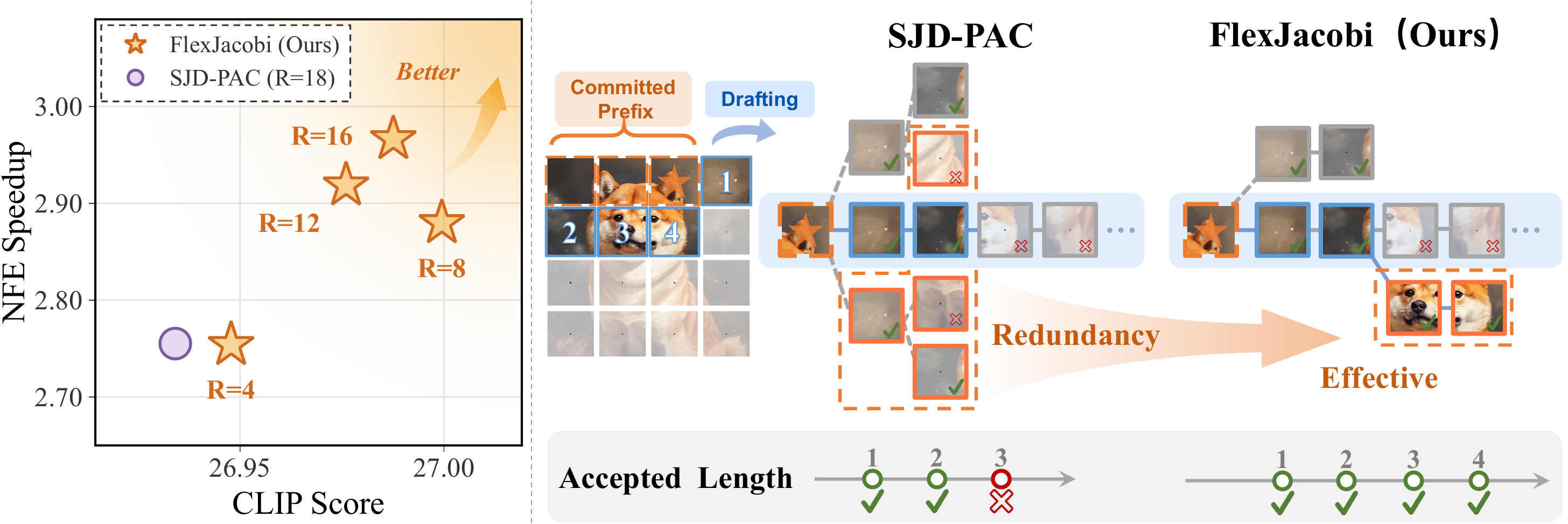}
        \caption{\textbf{FlexJacobi against SJD-PAC.}  \textbf{Performance(left)}: a better speed--quality trade-off with far fewer auxiliary nodes. \textbf{Topology(right)}: SJD-PAC's shallow local topology wastes auxiliary nodes, whereas FlexJacobi's topology effectively extends the accepted sequence.}
        \label{fig:motivation}
\end{figure}

Standard SJD, however, verifies only a single tentative trajectory, so a rejection prevents all subsequent tokens on that trajectory from contributing to the accepted sequence. Recent multi-candidate extensions\citep{kang2026sjdpac,lei2026pathrelax} address this limitation by introducing alternative continuations. SJD-PAC~\citep{kang2026sjdpac} makes an early exploration to introduce a shallow local candidates to alleviate frequent rejections at the beginning of the Jacobi path, demonstrating the potential value of additional speculation. Despite its effectiveness, we argue that auxiliary candidates can \textbf{contribute very differently} depending on where they are introduced: once a region of the Jacobi trajectory is already covered by sufficient alternatives, further expansion largely provides redundant recovery opportunities, whereas other positions may still lack useful continuations. As illustrated in Figure~\ref{fig:motivation}, in the local expansion used by SJD-PAC, additional candidates can improve recovery around early positions, but their contribution gradually saturates as alternatives accumulate within the same region. Redistributing the same speculative capacity to different positions can instead provide useful alternatives where verification would otherwise terminate. These observations suggest that simply adding more candidates is insufficient, and that efficient multi-candidate SJD \textbf{instead hinges on how the draft topology organizes} limited speculative capacity along the Jacobi trajectory.

In this paper, we propose FlexJacobi, a training-free framework for improving
auxiliary-candidate efficiency in multi-candidate SJD. FlexJacobi is built on two complementary design principles. First,an auxiliary continuation can contribute only when its preceding trajectory remains sufficiently supported and the current position still admits meaningful alternatives. We therefore design Verification-aware Topology Shaping (VTS), which uses the current draft distributions to prioritize continuation slots and shape a fixed auxiliary-node budget along the Jacobi trajectory. Second, an effective topology alone is insufficient if a continuation starts from an unsuitable token, since a rejected entry prevents the remaining continuation from contributing. Context-guided Hybrid Drafting (CHD) is further proposed, which exploits predictive-context consistency with previously generated visual tokens to select continuation entries. Additionally, since only the entry shares the original Jacobi prefix and thus has a valid cached predictive representation, CHD samples the continuation tail from cached draft distributions without additional target-model forward passes. 

Extensive experiments on Lumina-mGPT~\citep{liu2024luminamgpt} and Janus-Pro~\citep{chen2025januspro} demonstrate consistent decoding acceleration while maintaining competitive generation quality. \looseness=-1\relax {With the main-path length fixed, FlexJacobi with only $R=4$ auxiliary nodes nearly matches or surpasses SJD-PAC~\citep{kang2026sjdpac} with $R=18$ auxiliary nodes in NFE speedup (Figure~\ref{fig:motivation}). FlexJacobi achieves this speedup with only 22\% of SJD-PAC's auxiliary-node budget.} FlexJacobi is also complementary to relaxed-verification methods, providing further acceleration when combined with CSD~\citep{wang2026csd} and GSD~\citep{so2025gsd}.

Our contributions are summarized as follows:
\begin{itemize}

    \item We propose FlexJacobi, a training-free framework for efficient draft topology design in multi-candidate SJD. Its Verification-aware Topology Shaping (VTS) uses current draft distributions to organize short auxiliary continuations along the Jacobi trajectory under a fixed auxiliary-node budget.
    
    \item We introduce Context-guided Hybrid Drafting (CHD), which combines predictive-context-guided entry selection with cached draft-distribution sampling to construct effective auxiliary continuations. This hybrid design improves accepted length without additional model forward passes for drafting.
    
    \item We conduct extensive experiments across multiple autoregressive image generators and benchmarks, including controlled budget ablations and compatibility studies with relaxed-verification methods, consistently validating the effectiveness and generality of FlexJacobi.
    
\end{itemize}
     
\section{Preliminaries}
\label{sec:preliminaries}
\begin{figure}[t]
\begin{minipage}[t]{\linewidth}
    \centering
    \includegraphics[
        width=\linewidth
    ]{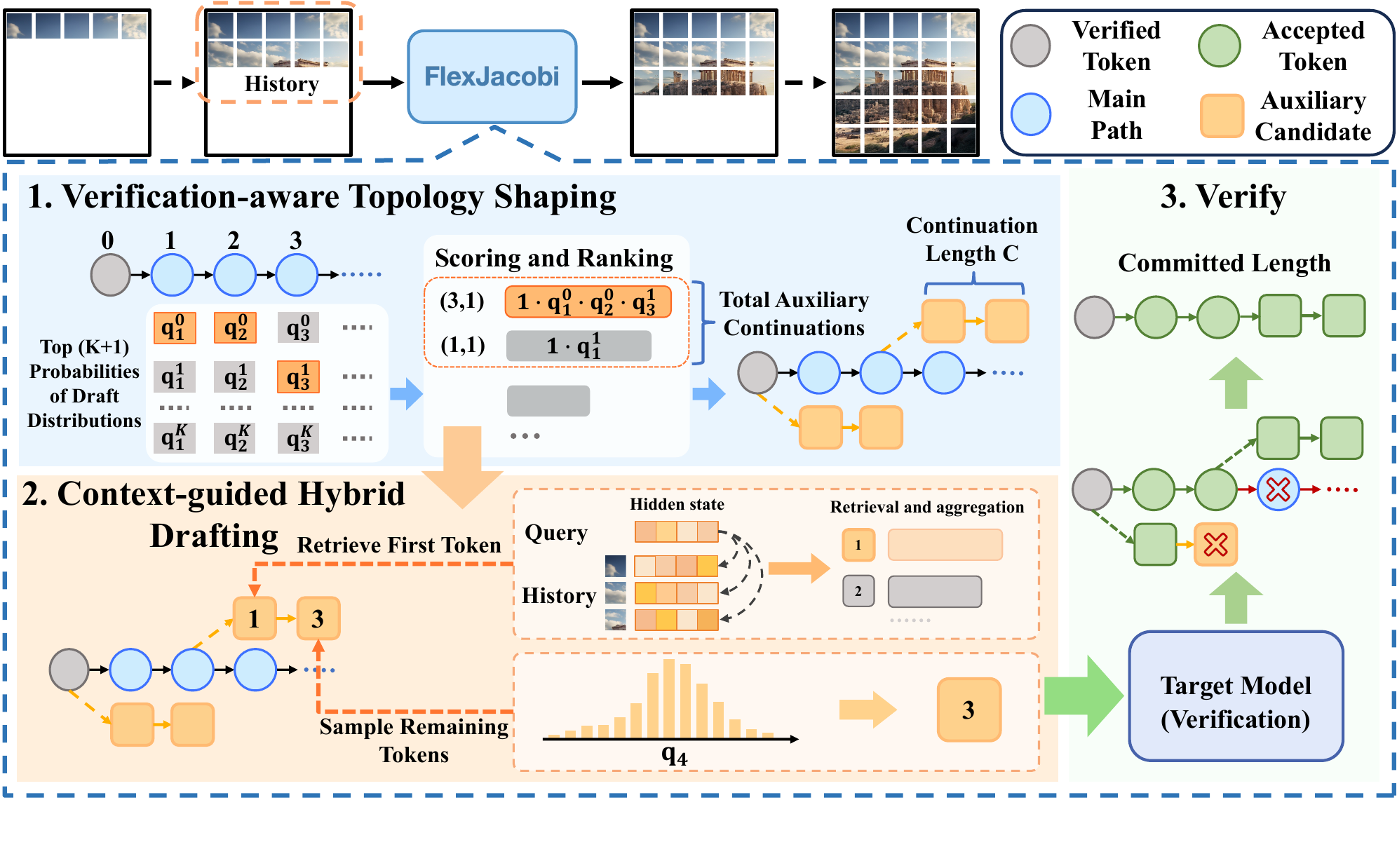}
    \caption{\textbf{Overview of FlexJacobi.} \textit{(Step~1)} uses ranked draft probabilities to allocate short auxiliary continuations. \textit{(Step~2)} retrieves entry tokens using hidden-state similarity and randomly samples the remaining tokens from the corresponding draft distributions. \textit{(Step~3)} evaluates all candidates and commits the accepted prefix.}
    \label{fig:overview}
\end{minipage}
\end{figure}

\subsection{Speculative Jacobi Decoding}
\label{sec:pre-notation}
\label{sec:pre-ar}

Given conditioning input $c$, an autoregressive text-to-image model parameterized by $\theta$ generates a sequence of $N$ tokens $x_{1:N}=(x_1,\ldots,x_N)$ from vocabulary $\mathcal{V}$. The generation probability is factorized as $p_\theta(x_{1:N}|c) = \prod_{n=1}^{N} p_\theta(x_n|c,x_{<n}), $ where \(x_{<n}=(x_1,\ldots,x_{n-1})\). Although autoregressive models achieve high-quality image generation, inference requires sequential evaluation of token distributions, resulting in substantial decoding latency for long visual token sequences.

\label{sec:pre-sjd}
\label{sec:pre-speculative}

Speculative Jacobi Decoding (SJD)~\citep{teng2025sjd} accelerates autoregressive image generation by iteratively refining multiple tentative tokens in parallel without introducing an additional draft model.

At each Jacobi iteration \(r\), SJD maintains a tentative trajectory of length \(L\): $Z^{(r)} = (z_1^{(r)},\ldots,z_L^{(r)}). $ Each $z_i^{(r)}$ is generated from its corresponding draft distribution: $ z_i^{(r)} \sim q_i^{(r)}(\cdot), \quad i=1,\ldots,L, $ where \(q_i^{(r)}\) denotes the proposal distribution at position \(i\). Therefore, the draft distributions $ Q^{(r)} = \{q_i^{(r)}\}_{i=1}^{L} $ define the current Jacobi trajectory \(Z^{(r)}\). 

Given the tentative trajectory, one forward pass of the target model computes the corresponding target distributions:
$$ p_i^{(r)}(v) = p_\theta \left( v \mid c, x_{<t}, z_{1:i-1}^{(r)} \right), \ \  v\in\mathcal V,$$
and then the draft proposed token \(z_i^{(r)}\) is accepted with probability
$$ \alpha_i(z_i^{(r)}) = \min \left( 1, \frac{ p_i^{(r)}(z_i^{(r)}) } { q_i^{(r)}(z_i^{(r)}) } \right). $$

When a token fails verification, SJD samples a bonus token from the residual distribution:
$ \tilde z_i \sim \operatorname{Norm} \left( [p_i^{(r)}-q_i^{(r)}]_+ \right), $ where $[f]_+(\cdot)=\max\{f(\cdot),0\}$ and $\operatorname{Norm}$ normalizes nonnegative values to sum to one\citep{leviathan2023speculative,chen2023speculative}. After verification, the updated predictions are reused to initialize the next Jacobi iteration, producing a new tentative trajectory and corresponding draft distributions. 

\subsection{Multi-Candidate Drafting in Speculative Jacobi Decoding}
In a standard SJD iteration, each position provides \textbf{only one tentative token}. Although tokens across positions are refined in parallel, verification still follows a single candidate sequence. Consequently, once a token fails verification, subsequent tokens in the same trajectory cannot contribute to the accepted sequence, leaving part of the speculative computation unused. To alleviate this limitation, recent works\citep{lei2026pathrelax, kang2026sjdpac} extend SJD with multi-candidate drafting, where additional candidate sequences are introduced to provide alternative verification paths beyond the original Jacobi trajectory. SJD-PAC~\citep{kang2026sjdpac} constructs a shallow local candidate tree for the next iteration after rejection. It extends one path into a long chain while the remaining branches terminate within the local tree. This structure provides multiple choices at early positions, whereas later positions on the extended path remain without additional branches. A more detailed discussion of related work is deferred to Appendix~\ref{sec:related} due to space limitations.

\begin{wrapfigure}{r}{0.48\linewidth}
  \vspace{\dimexpr-\intextsep-4pt\relax}
  \centering
  \includegraphics[width=\linewidth]{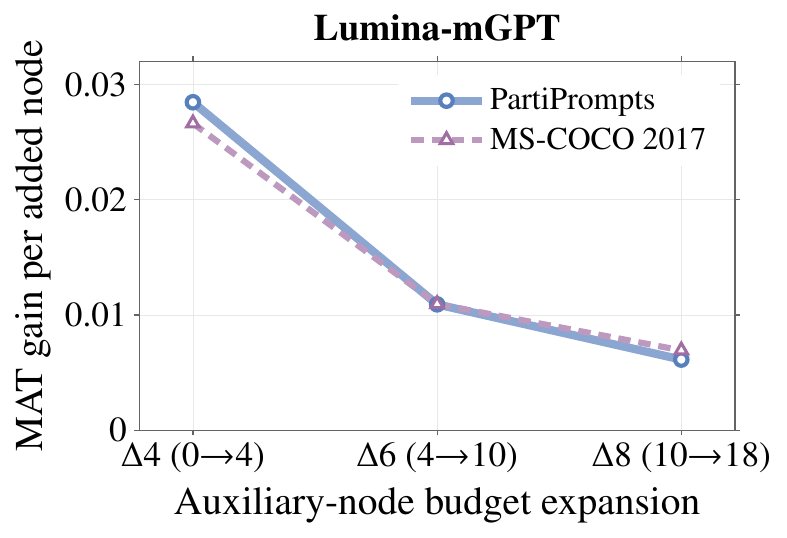}
  \caption{Gain in mean accepted length (MAT) per added auxiliary node in SJD-PAC.}
  \label{fig:sjdpac-marginal-gain}
  \vspace{8pt}
\end{wrapfigure}
\textbf{Our Motivation.} In SJD-PAC~\citep{kang2026sjdpac}, adding candidates within the local expansion does not necessarily increase accepted length. As illustrated in Figure~\ref{fig:motivation}, the highlighted auxiliary candidates do not extend acceptance beyond the prefixes already supported by the main path and the upper branches. Once early positions have sufficient alternatives, adding more local branches provides limited improvement in accepted length.
{We further investigate the benefits of local expansion by analyzing the marginal gain in mean accepted length (MAT) per additional auxiliary node as SJD-PAC's local candidate tree expands.
Specifically, we fix the main path while progressively increasing the branching factor from \(K=1\) to \(K=2,3,4\), corresponding to auxiliary-node budgets of \(R=0,4,10,18\).
The resulting node increments (\(\Delta 4\), \(\Delta 6\), and \(\Delta 8\)) are shown on the x-axis of Figure~\ref{fig:sjdpac-marginal-gain}.
As shown in Figure~\ref{fig:sjdpac-marginal-gain}, the marginal gain in mean accepted length (MAT) per additional auxiliary node decreases substantially as SJD-PAC's local candidate tree expands, consistently across both benchmarks.
Further experimental details and results are provided in Appendix~\ref{app:sjdpac-marginal-gain}.
This observation further highlights the limited benefits of adding more candidates to local expansions.} Meanwhile, a rejection farther along the main path still terminates verification because no alternative is available at that position. Placing a short continuation at the later rejected position instead extends the illustrated accepted sequence from two to four tokens. This motivates FlexJacobi to retain the complete Jacobi path and redistribute the fixed auxiliary-node budget into short continuations along it. This design raises two challenges: identifying positions where auxiliary continuations can contribute more to accepted length and constructing effective token alternatives at those positions.

\section{Methodology}
\label{sec:methodology}

{To address these challenges, we propose \textit{FlexJacobi}, \textbf{asking a different question}: given a limited auxiliary-node budget, which candidate continuations are most likely to translate speculative computation into practically accepted tokens?
To this end, we introduce \textbf{Verification-aware Topology Shaping (VTS)}, which determines how candidate continuations are distributed along the Jacobi trajectory, prioritizing positions that are more likely to extend the accepted sequence length.
To further accelerate decoding, we introduce \textbf{Context-guided Hybrid Drafting (CHD)} as an optional strategy to instantiate these continuations by combining predictive-context-guided entry selection with draft-distribution sampling.
Together, VTS and CHD aim to increase the accepted sequence length by addressing two distinct aspects of drafting: position selection and token assignment.
The resulting multi-candidate draft is jointly verified in a single target-model forward pass.}

\Needspace{7\baselineskip}
\subsection{Verification-aware Topology Shaping}
\label{sec:vts}
Recall that $
Z^{(r)}
=
\left(
z_1^{(r)},\ldots,z_L^{(r)}
\right) $ denotes the current Jacobi trajectory at iteration \(r\) with corresponding draft distributions $
Q^{(r)}
=
\left\{
q_i^{(r)}
\right\}_{i=1}^{L}$. We retain all \(L\) tokens in \(Z^{(r)}\) and use an auxiliary-node budget \(R\) to introduce additional candidate continuations along the trajectory, i.e., $R=B-L$, where \(B\) is a total draft-node budget. Given the current Jacobi trajectory and a limited auxiliary-node budget \(R\), VTS determines where auxiliary continuations should be attached and how many continuations should be allocated to each position. 

The key observation behind VTS is that auxiliary candidates have different potential to contribute to verification. A continuation attached at position \(i\) can only become useful when the verification process reaches that position and when additional alternatives at that position remain meaningful. Therefore, under a fixed auxiliary budget, candidate assignment should consider both the support of the preceding Jacobi trajectory and the availability of alternative predictions at the current position. Since the actual verification outcome depends on the target distributions obtained during the verification pass, it is unavailable during draft construction. VTS therefore derives an allocation priority from the current draft distributions \(Q^{(r)}\).

\textbf{Modeling Candidate Prioritization}. Specifically, for each position \(i\), let \(m_i^0 \ge m_i^1 \ge \cdots \ge m_i^K\) denote the \(K+1\) largest probabilities in the draft distribution \(q_i\), where \(K\) is the maximum number of auxiliary continuations that can be allocated to one position. We consider two factors when assigning priority to an auxiliary continuation. First, a continuation placed at position \(i\) depends on the preceding Jacobi positions being sufficiently supported. We use $ \prod_{j=1}^{i-1}m_j^0$ to measure the support of the preceding trajectory. Since $m_j^0$ is maximum probability, this term provides an optimistic upper bound over the realized draft-token probabilities. Using the maximum probability avoids suppressing all later candidate positions due to a single low-probability tentative token, which may still be accepted during verification. Second, the current position should still contain sufficient probability mass for additional candidates. The value $
m_i^k$ represents the draft support associated with the \(k\)-th auxiliary allocation at position \(i\). Larger values indicate that the current distribution still assigns non-negligible probability to additional candidate choices.
Combining these two factors, VTS assigns each candidate slot \((i,k)\) the priority score
\begin{equation}
    s_i^k
    =
    \left(\prod_{j=1}^{i-1}m_j^0\right)m_i^k,
    \qquad
    1\leq i\leq L,\quad 1\leq k\leq K.
    \label{eq:method-branch-score}
\end{equation}
This score serves as shaping criterion before verification. It does not directly represent the final acceptance probability, which depends on the target distributions computed during verification.

For numerical stability, we rank candidate slots using the equivalent log form:
\[
\log s_i^k
=
\sum_{j=1}^{i-1}\log m_j^0
+
\log m_i^k.
\]

The first term is the log-probability of the main-path prefix under the draft distributions. Since the target distributions are not yet available at this stage, this term serves as a draft-based proxy for the likelihood that the prefix will be accepted. The second term is the log draft probability of the $k$-th alternative token at position $i$. A position receives a higher priority when its preceding main-path tokens have high draft confidence and when the current position still has substantial draft probability mass for alternative tokens. 

\textbf{Allocating Candidate Continuations.} Subsequently, VTS sorts all candidate slots \((i,k)\) according to \(s_i^k\) and allocates auxiliary continuations in descending order until the auxiliary budget is exhausted. Each selected slot introduces a continuation of maximum length \(C\), shortened only when the remaining budget is insufficient. Let \(K_i\) denote the number of continuations allocated to position \(i\).
Since $
m_i^{k+1}\leq m_i^k$, we have $
s_i^{k+1}\leq s_i^k$. Therefore, allocating additional continuations repeatedly at the same position naturally receives decreasing priority, allowing other positions along the Jacobi trajectory to compete for the limited auxiliary budget.

\subsection{Context-guided Hybrid Drafting}
\label{sec:chd}
VTS determines the positions where auxiliary continuations are introduced, but the effectiveness of each continuation depends on whether its entry token provides a suitable alternative to the main Jacobi trajectory. If the entry token is rejected during verification, subsequent tokens on the same continuation cannot contribute to the accepted sequence. To this end, we further propose Context-guided Hybrid Drafting (CHD), focusing on constructing effective continuation entries while maintaining efficient speculative drafting. Motivated by CSD~\citep{wang2026csd}, which observes that smooth image regions contain visual redundancy, we view previously generated visual tokens as a potential source of candidate alternatives. Different from CSD, which exploits such redundancy by relaxing verification, CHD leverages it before verification to improve candidate construction. However, historical tokens may not always match the current prediction context, and spatial proximity alone does not guarantee compatibility. CHD therefore selects candidate entries according to the consistency between the current predictive context and historical visual tokens.


\textbf{Context-guided Entry Selection.} For each committed image token \(x_j\), we retain its normalized predictive representation $h_j$, which is derived from the final-layer states used to predict $x_j$. For the current Jacobi position \(i\), we construct the query representation $\widetilde h_i$ from the latest available predictive state associated with this position. Additionally, let $\mathcal I_i$ contain all eligible committed image positions within the local neighborhood of the current position. CHD aggregates historical candidates according to:
\begin{equation}
    w_i(v)
    =
    \sum_{j\in\mathcal I_i}
    \mathbf{1}\{x_j=v\}
    \exp\left(
        \frac{\operatorname{sim}(\widetilde h_i,h_j)}{\tau}
    \right),
    \label{eq:method-retrieval-score}
\end{equation}
where $\operatorname{sim}$ denotes cosine similarity and $\tau>0$ controls the similarity weighting. The score favors tokens that have appeared under predictive contexts similar to the current one. Multiple historical occurrences reinforce candidates that repeatedly appear in compatible contexts. We select up to $K_i$ distinct entry tokens from retrieved candidates in descending score order. The main-path token $z_i$ is excluded to avoid duplicating the existing Jacobi trajectory. If fewer valid historical candidates are available, the remaining entry tokens are sampled from \(q_i^{(r)}\) without replacement.

\textbf{Continuation Sampling from Draft Distributions.} Before divergence, the candidate entry at position \(i\) follows the same prefix: $(x_{<t}, z_1^{(r)},\ldots,z_{i-1}^{(r)}),$ so the cached predictive representation $\tilde h_i^{(r)}$ remains valid for selecting alternative entry tokens. Once an alternative entry token is inserted, the continuation follows a different autoregressive prefix: $(x_{<t},z_1^{(r)},\ldots,z_{i-1}^{(r)},y_i^{(i,k)}).$ The predictive states of subsequent positions under this new prefix have not been computed. Obtaining them would require additional target-model forward passes. Therefore, CHD samples the remaining continuation tokens from the cached draft distributions: $y_j^{(i,k)} \sim q_j^{(r)}(\cdot)$. The resulting continuation combines a predictive-context-guided entry token with a draft-distribution-based continuation tail. This hybrid design applies context guidance where the required predictive representation is available, while reusing existing draft predictions after branch divergence without additional model forward passes for drafting.

\subsection{Multi-Candidate Verification and Update}
After VTS determines the continuation topology and CHD constructs the corresponding auxiliary continuations, the resulting multi-candidate draft is jointly evaluated by the target model~\citep{miao2024specinfer,cai2024medusa}.
{For CHD-selected entries, we use the token's probability under the draft distribution as the draft-side probability during verification.
Specifically, for a continuation-entry token \(x_{\mathrm{entry}}\) at position \(i\), the verifier uses \(q_i(x_{\mathrm{entry}})\), where \(q_i\) is the draft distribution predicted at that position in the current iteration.
Since CHD retrieves entry tokens rather than sampling them directly from the draft distribution, enabling CHD makes FlexJacobi a lossy decoding method.}
The target model computes branch-specific verification distributions according to each candidate prefix. The accepted prefix is committed following the multi-candidate SJD verification procedure.
{%
Additional details on the verification procedure are provided in
Appendix~\ref{app:sjdpac-verification}.}
After verification, the accepted tokens and updated predictions are reused to initialize the next Jacobi iteration: $
Z^{(r+1)},\quad Q^{(r+1)}.$ The predictive representations produced during the same target-model evaluation are cached for future CHD construction.
FlexJacobi therefore improves multi-candidate speculative Jacobi decoding by shaping where auxiliary continuations are introduced and improving how their auxiliary candidates are drafted, while preserving the original iterative decoding framework without additional training or drafting forward passes. The pseudocode is provided in Appendix~\ref{app:algorithm}.

\section{Experiments}
\label{sec:experiments}

\subsection{Experimental Setup}
\label{sec:experimental-setup}
We evaluate FlexJacobi on Lumina-mGPT-7B~\citep{liu2024luminamgpt} and
Janus-Pro-7B~\citep{chen2025januspro}. Experiments use the MS-COCO 2017
validation set~\citep{lin2014coco} and
PartiPrompts~\citep{yu2022parti}. We compare against standard AR decoding
and six training-free speculative Jacobi decoding methods. Efficiency is
measured by decoding latency and the number of function evaluations (NFE).
{The reported latency encompasses the entire autoregressive token-decoding process, including target-model computation, verification, and decoding-state updates. For FlexJacobi, it additionally accounts for the overhead of retrieval and dynamic topology construction.}
We assess image quality using CLIP Score ~\citep{radford2021clip} on both benchmarks and FID~\citep{heusel2017fid} on
MS-COCO 2017. Experiments run on NVIDIA RTX 4090 GPU with
FlexJacobi's total draft-node budget fixed at $B=64$.
Detailed experimental settings are provided in
Appendix~\ref{app:experimental-details}.

\begin{table}[t]
\centering
\caption{Decoding speed and image quality of Lumina-mGPT-7B~\citep{liu2024luminamgpt} on Parti-Prompts~\citep{yu2022parti} and MS-COCO 2017~\citep{lin2014coco}. The champion and the runner-up are highlighted in \textbf{bold} and \underline{underline}.}
\label{tab:results-lumina}
\small
\setlength{\tabcolsep}{0pt}
\renewcommand{\arraystretch}{1.10}
\newlength{\luminamethodcolwidth}
\settowidth{\luminamethodcolwidth}{SJD-PAC~\citep{kang2026sjdpac}}%
\begin{tabularx}{\linewidth}{@{}l*{5}{>{\hsize=.93\hsize\centering\arraybackslash}X}>{\hsize=1.35\hsize\centering\arraybackslash}X@{}}
\toprule
\multicolumn{1}{c}{\multirow{2}{*}{\makebox[\luminamethodcolwidth][c]{\textbf{Method}}}} & \multirow{2}{*}{\textbf{Latency}$\downarrow$} & \multirow{2}{*}{\textbf{NFE}$\downarrow$} & \multicolumn{2}{c}{\textbf{Speedup}$\uparrow$} & \multirow{2}{*}{\textbf{FID}$\downarrow$} & \multirow{2}{*}{\textbf{CLIP-Score}$\uparrow$} \\
\cmidrule(lr){4-5}
 & & & \textbf{Latency} & \textbf{NFE} & & \\
\midrule
\multicolumn{7}{@{}l}{\textbf{Parti-Prompts}} \\
Vanilla AR & \cellcolor[rgb]{0.967, 0.980, 0.992} 68.46s & \cellcolor[rgb]{0.967, 0.980, 0.992} 2357.00 & \cellcolor[rgb]{0.967, 0.980, 0.992} 1.00\(\times\) & \cellcolor[rgb]{0.967, 0.980, 0.992} 1.00\(\times\) & \cellcolor[rgb]{0.972, 0.983, 0.993} --- & \cellcolor[rgb]{0.800, 0.879, 0.948} 26.86 \\
SJD~\citep{teng2025sjd} & \cellcolor[rgb]{0.943, 0.965, 0.985} 33.91s & \cellcolor[rgb]{0.943, 0.965, 0.985} 1032.41 & \cellcolor[rgb]{0.943, 0.965, 0.985} 2.02\(\times\) & \cellcolor[rgb]{0.943, 0.965, 0.985} 2.28\(\times\) & \cellcolor[rgb]{0.972, 0.983, 0.993} --- & \cellcolor[rgb]{0.780, 0.867, 0.943} \textbf{26.91} \\
GSD~\citep{so2025gsd} & \cellcolor[rgb]{0.871, 0.920, 0.964} 22.22s & \cellcolor[rgb]{0.895, 0.935, 0.971} 654.58 & \cellcolor[rgb]{0.871, 0.920, 0.964} 3.08\(\times\) & \cellcolor[rgb]{0.895, 0.935, 0.971} 3.60\(\times\) & \cellcolor[rgb]{0.972, 0.983, 0.993} --- & \cellcolor[rgb]{0.859, 0.915, 0.963} 26.73 \\
CSD~\citep{wang2026csd} & \cellcolor[rgb]{0.919, 0.950, 0.978} 27.22s & \cellcolor[rgb]{0.919, 0.950, 0.978} 851.25 & \cellcolor[rgb]{0.919, 0.950, 0.978} 2.51\(\times\) & \cellcolor[rgb]{0.919, 0.950, 0.978} 2.77\(\times\) & \cellcolor[rgb]{0.972, 0.983, 0.993} --- & \cellcolor[rgb]{0.837, 0.902, 0.958} 26.78 \\
SCD~\citep{so2026scd} & \cellcolor[rgb]{0.823, 0.890, 0.950} \underline{21.15s} & \cellcolor[rgb]{0.871, 0.920, 0.964} 539.88 & \cellcolor[rgb]{0.823, 0.890, 0.950} \underline{3.24\(\times\)} & \cellcolor[rgb]{0.871, 0.920, 0.964} 4.37\(\times\) & \cellcolor[rgb]{0.972, 0.983, 0.993} --- & \cellcolor[rgb]{0.815, 0.888, 0.952} 26.83 \\
PathSpec~\citep{lei2026pathrelax} & \cellcolor[rgb]{0.895, 0.935, 0.971} 26.88s & \cellcolor[rgb]{0.847, 0.905, 0.957} 524.88 & \cellcolor[rgb]{0.895, 0.935, 0.971} 2.55\(\times\) & \cellcolor[rgb]{0.847, 0.905, 0.957} 4.49\(\times\) & \cellcolor[rgb]{0.972, 0.983, 0.993} --- & \cellcolor[rgb]{0.967, 0.980, 0.991} 26.47 \\
SJD-PAC~\citep{kang2026sjdpac} & \cellcolor[rgb]{0.847, 0.905, 0.957} 21.21s & \cellcolor[rgb]{0.823, 0.890, 0.950} \underline{518.96} & \cellcolor[rgb]{0.847, 0.905, 0.957} 3.23\(\times\) & \cellcolor[rgb]{0.823, 0.890, 0.950} \underline{4.54\(\times\)} & \cellcolor[rgb]{0.972, 0.983, 0.993} --- & \cellcolor[rgb]{0.820, 0.891, 0.953} 26.82 \\
\textbf{FlexJacobi (Ours)} & \cellcolor[rgb]{0.800, 0.875, 0.943} \textbf{16.99s} & \cellcolor[rgb]{0.800, 0.875, 0.943} \textbf{458.94} & \cellcolor[rgb]{0.800, 0.875, 0.943} \textbf{4.03\(\times\)} & \cellcolor[rgb]{0.800, 0.875, 0.943} \textbf{5.14\(\times\)} & \cellcolor[rgb]{0.972, 0.983, 0.993} --- & \cellcolor[rgb]{0.788, 0.872, 0.945} \underline{26.89} \\
\midrule
\multicolumn{7}{@{}l}{\textbf{MS-COCO 2017}} \\
Vanilla AR & \cellcolor[rgb]{0.967, 0.980, 0.992} 68.43s & \cellcolor[rgb]{0.967, 0.980, 0.992} 2357.00 & \cellcolor[rgb]{0.967, 0.980, 0.992} 1.00\(\times\) & \cellcolor[rgb]{0.967, 0.980, 0.992} 1.00\(\times\) & \cellcolor[rgb]{0.780, 0.867, 0.943} \textbf{29.32} & \cellcolor[rgb]{0.798, 0.878, 0.948} \underline{26.34} \\
SJD~\citep{teng2025sjd} & \cellcolor[rgb]{0.943, 0.965, 0.985} 34.82s & \cellcolor[rgb]{0.943, 0.965, 0.985} 1060.32 & \cellcolor[rgb]{0.943, 0.965, 0.985} 1.97\(\times\) & \cellcolor[rgb]{0.943, 0.965, 0.985} 2.22\(\times\) & \cellcolor[rgb]{0.788, 0.872, 0.946} 29.77 & \cellcolor[rgb]{0.803, 0.881, 0.949} 26.32 \\
GSD~\citep{so2025gsd} & \cellcolor[rgb]{0.871, 0.920, 0.964} 23.08s & \cellcolor[rgb]{0.895, 0.935, 0.971} 678.59 & \cellcolor[rgb]{0.871, 0.920, 0.964} 2.97\(\times\) & \cellcolor[rgb]{0.895, 0.935, 0.971} 3.47\(\times\) & \cellcolor[rgb]{0.834, 0.900, 0.958} 32.30 & \cellcolor[rgb]{0.840, 0.903, 0.959} 26.23 \\
CSD~\citep{wang2026csd} & \cellcolor[rgb]{0.919, 0.950, 0.978} 28.45s & \cellcolor[rgb]{0.919, 0.950, 0.978} 888.85 & \cellcolor[rgb]{0.919, 0.950, 0.978} 2.41\(\times\) & \cellcolor[rgb]{0.919, 0.950, 0.978} 2.65\(\times\) & \cellcolor[rgb]{0.814, 0.887, 0.952} 31.18 & \cellcolor[rgb]{0.835, 0.900, 0.957} 26.24 \\
SCD~\citep{so2026scd} & \cellcolor[rgb]{0.847, 0.905, 0.957} 22.27s & \cellcolor[rgb]{0.871, 0.920, 0.964} 568.18 & \cellcolor[rgb]{0.847, 0.905, 0.957} 3.07\(\times\) & \cellcolor[rgb]{0.871, 0.920, 0.964} 4.15\(\times\) & \cellcolor[rgb]{0.787, 0.871, 0.945} 29.73 & \cellcolor[rgb]{0.780, 0.867, 0.943} \textbf{26.38} \\
PathSpec~\citep{lei2026pathrelax} & \cellcolor[rgb]{0.895, 0.935, 0.971} 27.70s & \cellcolor[rgb]{0.823, 0.890, 0.950} \underline{539.35} & \cellcolor[rgb]{0.895, 0.935, 0.971} 2.47\(\times\) & \cellcolor[rgb]{0.823, 0.890, 0.950} \underline{4.37\(\times\)} & \cellcolor[rgb]{0.967, 0.980, 0.992} 39.56 & \cellcolor[rgb]{0.967, 0.980, 0.991} 25.91 \\
SJD-PAC~\citep{kang2026sjdpac} & \cellcolor[rgb]{0.823, 0.890, 0.950} \underline{22.20s} & \cellcolor[rgb]{0.847, 0.905, 0.957} 542.25 & \cellcolor[rgb]{0.823, 0.890, 0.950} \underline{3.08\(\times\)} & \cellcolor[rgb]{0.847, 0.905, 0.957} 4.35\(\times\) & \cellcolor[rgb]{0.784, 0.869, 0.944} \underline{29.57} & \cellcolor[rgb]{0.803, 0.881, 0.949} 26.32 \\
\textbf{FlexJacobi (Ours)} & \cellcolor[rgb]{0.800, 0.875, 0.943} \textbf{17.80s} & \cellcolor[rgb]{0.800, 0.875, 0.943} \textbf{480.18} & \cellcolor[rgb]{0.800, 0.875, 0.943} \textbf{3.84\(\times\)} & \cellcolor[rgb]{0.800, 0.875, 0.943} \textbf{4.91\(\times\)} & \cellcolor[rgb]{0.806, 0.883, 0.950} 30.77 & \cellcolor[rgb]{0.820, 0.891, 0.953} 26.28 \\
\bottomrule
\end{tabularx}
\end{table}

\subsection{EXPERIMENTAL RESULTS}
\label{sec:main-results}
We organize our experiments around three research questions.
We assess FlexJacobi's overall performance, examine the contributions of its drafting components and evaluate its compatibility with relaxed verification.

\subsubsection{Main results}
\researchquestion{Can FlexJacobi accelerate AR generation without sacrificing image quality?}
\begin{table}[t]
\centering
\caption{Decoding speed and image quality of Janus-Pro-7B~\citep{chen2025januspro} on Parti-Prompts~\citep{yu2022parti} and MS-COCO 2017~\citep{lin2014coco}. The champion and the runner-up are highlighted in \textbf{bold} and \underline{underline}.}
\label{tab:results-janus}
\small
\setlength{\tabcolsep}{0pt}
\renewcommand{\arraystretch}{1.10}
\newlength{\janusmethodcolwidth}
\settowidth{\janusmethodcolwidth}{SJD-PAC~\citep{kang2026sjdpac}}%
\begin{tabularx}{\linewidth}{@{}l*{5}{>{\hsize=.93\hsize\centering\arraybackslash}X}>{\hsize=1.35\hsize\centering\arraybackslash}X@{}}
\toprule
\multicolumn{1}{c}{\multirow{2}{*}{\makebox[\janusmethodcolwidth][c]{\textbf{Method}}}} & \multirow{2}{*}{\textbf{Latency}$\downarrow$} & \multirow{2}{*}{\textbf{NFE}$\downarrow$} & \multicolumn{2}{c}{\textbf{Speedup}$\uparrow$} & \multirow{2}{*}{\textbf{FID}$\downarrow$} & \multirow{2}{*}{\textbf{CLIP-Score}$\uparrow$} \\
\cmidrule(lr){4-5}
 & & & \textbf{Latency} & \textbf{NFE} & & \\
\midrule
\multicolumn{7}{@{}l}{\textbf{Parti-Prompts}} \\
Vanilla AR & \cellcolor[rgb]{0.973, 0.985, 0.964} 9.88s & \cellcolor[rgb]{0.973, 0.985, 0.964} 576.00 & \cellcolor[rgb]{0.973, 0.985, 0.964} 1.00\(\times\) & \cellcolor[rgb]{0.973, 0.985, 0.964} 1.00\(\times\) & \cellcolor[rgb]{0.986, 0.992, 0.981} --- & \cellcolor[rgb]{0.810, 0.896, 0.750} \textbf{26.99} \\
SJD~\citep{teng2025sjd} & \cellcolor[rgb]{0.906, 0.946, 0.881} 6.04s & \cellcolor[rgb]{0.928, 0.959, 0.909} 278.28 & \cellcolor[rgb]{0.906, 0.946, 0.881} 1.64\(\times\) & \cellcolor[rgb]{0.928, 0.959, 0.909} 2.07\(\times\) & \cellcolor[rgb]{0.986, 0.992, 0.981} --- & \cellcolor[rgb]{0.849, 0.918, 0.802} \underline{26.96} \\
GSD~\citep{so2025gsd} & \cellcolor[rgb]{0.928, 0.959, 0.909} 6.25s & \cellcolor[rgb]{0.950, 0.972, 0.936} 279.20 & \cellcolor[rgb]{0.928, 0.959, 0.909} 1.58\(\times\) & \cellcolor[rgb]{0.950, 0.972, 0.936} 2.06\(\times\) & \cellcolor[rgb]{0.986, 0.992, 0.981} --- & \cellcolor[rgb]{0.928, 0.961, 0.906} 26.90 \\
CSD~\citep{wang2026csd} & \cellcolor[rgb]{0.884, 0.933, 0.853} 5.01s & \cellcolor[rgb]{0.906, 0.946, 0.881} 239.43 & \cellcolor[rgb]{0.884, 0.933, 0.853} 1.97\(\times\) & \cellcolor[rgb]{0.906, 0.946, 0.881} 2.41\(\times\) & \cellcolor[rgb]{0.986, 0.992, 0.981} --- & \cellcolor[rgb]{0.885, 0.937, 0.849} 26.93 \\
SCD~\citep{so2026scd} & \cellcolor[rgb]{0.950, 0.972, 0.936} 6.44s & \cellcolor[rgb]{0.884, 0.933, 0.853} 226.50 & \cellcolor[rgb]{0.950, 0.972, 0.936} 1.53\(\times\) & \cellcolor[rgb]{0.884, 0.933, 0.853} 2.54\(\times\) & \cellcolor[rgb]{0.986, 0.992, 0.981} --- & \cellcolor[rgb]{0.932, 0.963, 0.911} 26.89 \\
PathSpec~\citep{lei2026pathrelax} & \cellcolor[rgb]{0.862, 0.920, 0.825} 4.97s & \cellcolor[rgb]{0.818, 0.894, 0.769} \textbf{162.45} & \cellcolor[rgb]{0.862, 0.920, 0.825} 1.99\(\times\) & \cellcolor[rgb]{0.818, 0.894, 0.769} \textbf{3.55\(\times\)} & \cellcolor[rgb]{0.986, 0.992, 0.981} --- & \cellcolor[rgb]{0.958, 0.977, 0.945} 26.87 \\
SJD-PAC~\citep{kang2026sjdpac} & \cellcolor[rgb]{0.840, 0.907, 0.797} \underline{4.94s} & \cellcolor[rgb]{0.862, 0.920, 0.825} 208.07 & \cellcolor[rgb]{0.840, 0.907, 0.797} \underline{2.00\(\times\)} & \cellcolor[rgb]{0.862, 0.920, 0.825} 2.77\(\times\) & \cellcolor[rgb]{0.986, 0.992, 0.981} --- & \cellcolor[rgb]{0.954, 0.975, 0.940} 26.88 \\
\textbf{FlexJacobi (Ours)} & \cellcolor[rgb]{0.818, 0.894, 0.769} \textbf{4.53s} & \cellcolor[rgb]{0.840, 0.907, 0.797} \underline{164.85} & \cellcolor[rgb]{0.818, 0.894, 0.769} \textbf{2.18\(\times\)} & \cellcolor[rgb]{0.840, 0.907, 0.797} \underline{3.49\(\times\)} & \cellcolor[rgb]{0.986, 0.992, 0.981} --- & \cellcolor[rgb]{0.972, 0.984, 0.963} 26.86 \\
\midrule
\multicolumn{7}{@{}l}{\textbf{MS-COCO 2017}} \\
Vanilla AR & \cellcolor[rgb]{0.973, 0.985, 0.964} 9.88s & \cellcolor[rgb]{0.973, 0.985, 0.964} 576.00 & \cellcolor[rgb]{0.973, 0.985, 0.964} 1.00\(\times\) & \cellcolor[rgb]{0.973, 0.985, 0.964} 1.00\(\times\) & \cellcolor[rgb]{0.954, 0.975, 0.939} 27.71 & \cellcolor[rgb]{0.840, 0.913, 0.790} 27.40 \\
SJD~\citep{teng2025sjd} & \cellcolor[rgb]{0.906, 0.946, 0.881} 6.38s & \cellcolor[rgb]{0.928, 0.959, 0.909} 294.38 & \cellcolor[rgb]{0.906, 0.946, 0.881} 1.55\(\times\) & \cellcolor[rgb]{0.928, 0.959, 0.909} 1.96\(\times\) & \cellcolor[rgb]{0.972, 0.985, 0.963} 27.82 & \cellcolor[rgb]{0.937, 0.966, 0.917} 27.35 \\
GSD~\citep{so2025gsd} & \cellcolor[rgb]{0.928, 0.959, 0.909} 6.61s & \cellcolor[rgb]{0.950, 0.972, 0.936} 295.15 & \cellcolor[rgb]{0.928, 0.959, 0.909} 1.50\(\times\) & \cellcolor[rgb]{0.950, 0.972, 0.936} 1.95\(\times\) & \cellcolor[rgb]{0.959, 0.978, 0.946} 27.74 & \cellcolor[rgb]{0.926, 0.959, 0.902} 27.35 \\
CSD~\citep{wang2026csd} & \cellcolor[rgb]{0.884, 0.933, 0.853} 5.42s & \cellcolor[rgb]{0.906, 0.946, 0.881} 259.59 & \cellcolor[rgb]{0.884, 0.933, 0.853} 1.82\(\times\) & \cellcolor[rgb]{0.906, 0.946, 0.881} 2.22\(\times\) & \cellcolor[rgb]{0.916, 0.954, 0.890} 27.47 & \cellcolor[rgb]{0.972, 0.984, 0.963} 27.33 \\
SCD~\citep{so2026scd} & \cellcolor[rgb]{0.950, 0.972, 0.936} 6.85s & \cellcolor[rgb]{0.884, 0.933, 0.853} 242.77 & \cellcolor[rgb]{0.950, 0.972, 0.936} 1.44\(\times\) & \cellcolor[rgb]{0.884, 0.933, 0.853} 2.37\(\times\) & \cellcolor[rgb]{0.936, 0.965, 0.916} 27.60 & \cellcolor[rgb]{0.831, 0.907, 0.777} \underline{27.40} \\
PathSpec~\citep{lei2026pathrelax} & \cellcolor[rgb]{0.840, 0.907, 0.797} \underline{5.22s} & \cellcolor[rgb]{0.818, 0.894, 0.769} \textbf{171.81} & \cellcolor[rgb]{0.840, 0.907, 0.797} \underline{1.90\(\times\)} & \cellcolor[rgb]{0.818, 0.894, 0.769} \textbf{3.35\(\times\)} & \cellcolor[rgb]{0.810, 0.896, 0.750} \textbf{26.80} & \cellcolor[rgb]{0.954, 0.975, 0.940} 27.34 \\
SJD-PAC~\citep{kang2026sjdpac} & \cellcolor[rgb]{0.862, 0.920, 0.825} 5.29s & \cellcolor[rgb]{0.862, 0.920, 0.825} 222.85 & \cellcolor[rgb]{0.862, 0.920, 0.825} 1.87\(\times\) & \cellcolor[rgb]{0.862, 0.920, 0.825} 2.59\(\times\) & \cellcolor[rgb]{0.941, 0.968, 0.922} 27.63 & \cellcolor[rgb]{0.810, 0.896, 0.750} \textbf{27.41} \\
\textbf{FlexJacobi (Ours)} & \cellcolor[rgb]{0.818, 0.894, 0.769} \textbf{4.85s} & \cellcolor[rgb]{0.840, 0.907, 0.797} \underline{176.40} & \cellcolor[rgb]{0.818, 0.894, 0.769} \textbf{2.04\(\times\)} & \cellcolor[rgb]{0.840, 0.907, 0.797} \underline{3.27\(\times\)} & \cellcolor[rgb]{0.824, 0.904, 0.769} \underline{26.89} & \cellcolor[rgb]{0.966, 0.981, 0.955} 27.33 \\
\bottomrule
\end{tabularx}
\end{table}

\textbf{Quantitative results.} Tables~\ref{tab:results-lumina} and~\ref{tab:results-janus} summarize the
main results in efficiency and image quality on Lumina-mGPT-7B~\citep{liu2024luminamgpt} and
Janus-Pro-7B~\citep{chen2025januspro}, respectively. Our~method~achieves the lowest wall-clock latency on both Parti-Prompts~\citep{yu2022parti} and MS-COCO 2017 validation set~\citep{lin2014coco} while maintaining competitive generation quality.

For Lumina-mGPT-7B, FlexJacobi reduces the decoding latency to $16.99$\,s on Parti-Prompts and $17.80$\,s on MS-COCO 2017, corresponding to $4.03\times$ and $3.84\times$ speedups over standard AR decoding. It also achieves the lowest NFE on both benchmarks, with $458.94$ and $480.18$, respectively. Compared with SJD-PAC, one of the strongest baselines, FlexJacobi consistently
reduces decoding latency on both benchmarks while maintaining competitive generation quality.

For Janus-Pro-7B, FlexJacobi achieves latencies of $4.53$\,s and $4.85$\,s, giving $2.18\times$ and $2.04\times$ speedups over AR decoding. PathSpec attains slightly lower NFE, but requires a larger $72$-node draft compared with $64$ nodes in FlexJacobi, and consequently has higher wall-clock latency on both benchmarks. FlexJacobi also maintains comparable CLIP scores and achieves an FID of $26.89$ on MS-COCO 2017, close to PathSpec at $26.80$ and better than standard AR decoding at $27.71$. Overall, these results show that FlexJacobi consistently improves decoding speed while preserving a competitive speed--quality trade-off.

\begin{figure}[H]
    \centering
    \includegraphics[width=0.92\linewidth]{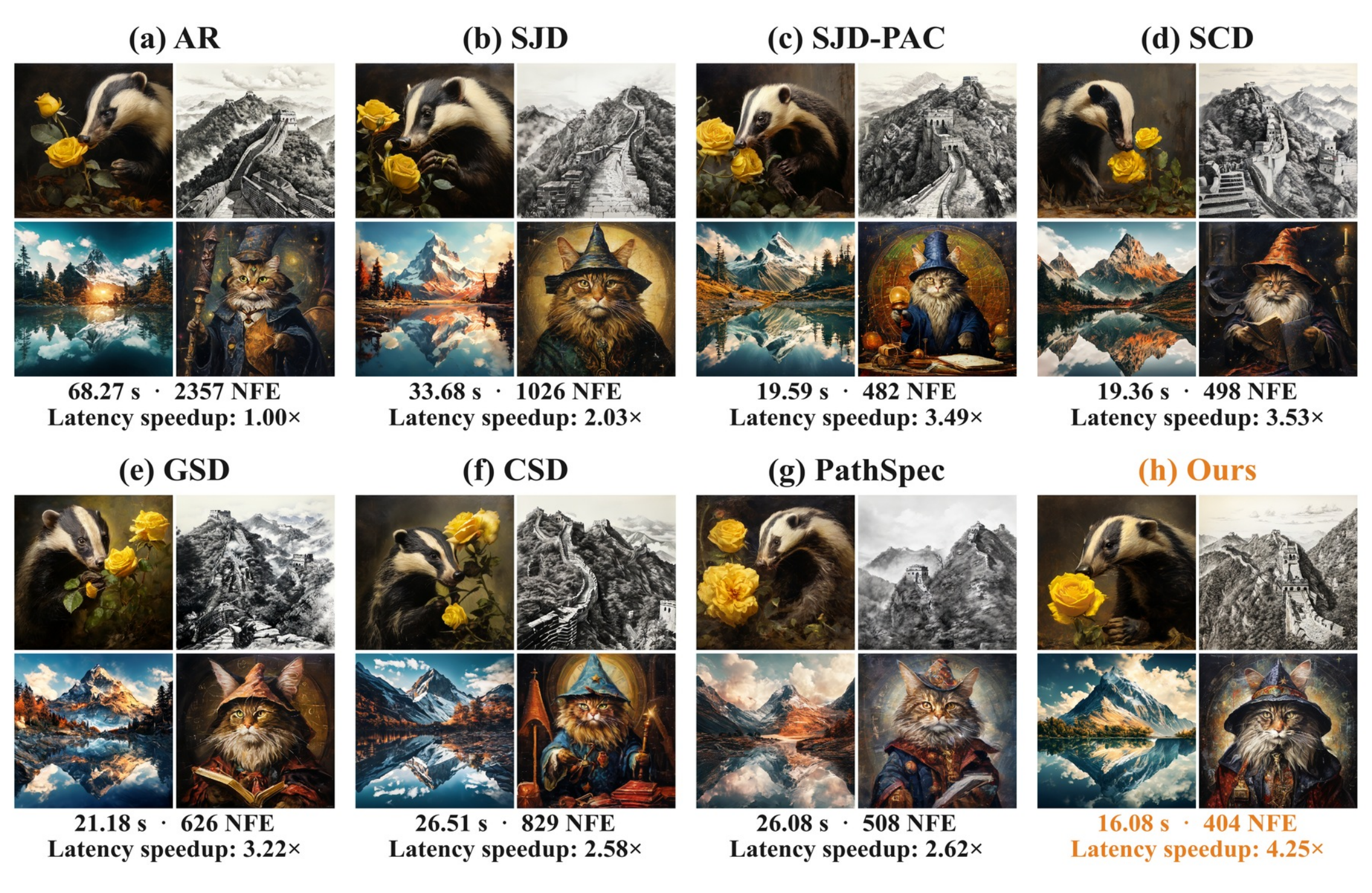}
    \caption{Qualitative comparison on PartiPrompts using Lumina-mGPT.}
    \label{fig:luminamgpt-parti}
\end{figure}

\paragraph{Qualitative Results.}
Figure~\ref{fig:luminamgpt-parti} presents representative samples generated by FlexJacobi and the compared decoding methods under the same prompts. Consistent with the quantitative results, FlexJacobi preserves the main visual content and semantic alignment of the generated images while substantially reducing decoding latency. More qualitative results are provided in Appendix~\ref{sec: Additional Qualitative Results}.

{To further evaluate image quality, we introduce two additional fine-grained metrics, VQAScore~\citep{lin2024vqascore} and TIFA~\citep{hu2023tifa}, to provide a more comprehensive assessment of the generated images. Detailed results are presented in Appendices~\ref{app:fine-grained-quality} and~\ref{app:multi-seed-evaluation}.}

\begin{experimentfindings}
FlexJacobi achieves the lowest decoding latency across both models and benchmarks while maintaining competitive CLIP and FID scores.
\end{experimentfindings}

\subsubsection{Ablation studies}
\label{sec:ablations}

\researchquestion{What makes the draft construction of FlexJacobi effective?}

The overall results demonstrate the efficiency of FlexJacobi, but they do not explain where the gain comes from. To reveal the specific sources of the observed improvement, we conduct the ablation study in two stages.

\noindent\begin{minipage}[t]{0.495\linewidth}
\vspace{0pt}\textbf{Draft construction.}\quad
We vary the auxiliary-node budget $R$ without retrieval and fix the main path at 46 nodes to match SJD-PAC~\citep{kang2026sjdpac}. Figure~\ref{fig:auxiliary-nodes} shows that FlexJacobi achieves NFE speedup of $4.59\times$ with only $R=4$, surpassing SJD-PAC with $R=18$. NFE speedup further increases to $4.84\times$ at $R=16$ while CLIP scores remain stable. By distributing short continuations along the main path, FlexJacobi achieves higher acceleration with fewer auxiliary nodes. These results demonstrate the effectiveness of our draft construction and its robustness across the auxiliary-node budgets. Consistent trends are observed on Janus-Pro-7B, as detailed in Appendix~\ref{sec: Additional_construction}.
\end{minipage}\hfill
\begin{minipage}[t]{0.48\linewidth}
  \vspace{0pt}\centering
  \includegraphics[width=\linewidth]{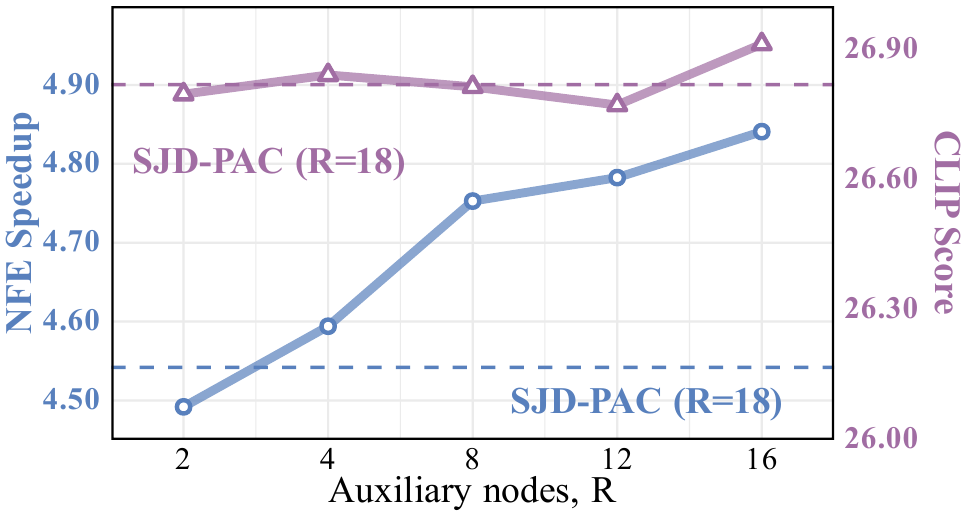}
  \captionof{figure}{Effect of the auxiliary-node budget on PartiPrompts using Lumina-mGPT. Dashed lines denote the SJD-PAC configuration.}
  \label{fig:auxiliary-nodes}
\end{minipage}\par

{Notably, with CHD disabled in this setting, we observe that simply reshaping the draft topology of SJD-PAC through VTS can lead to substantial improvements in decoding speed.
This suggests that the local expansion strategy adopted by SJD-PAC does not fully exploit the available auxiliary-node budget, whereas VTS enables more effective node allocation.
To further validate the effectiveness of VTS, we compare it against four alternative allocation strategies under identical experimental settings: Uniform, Random, Local-prob, and Entropy.
The experimental results show that VTS achieves the best performance in terms of both latency and NFE, further demonstrating the effectiveness of its position-selection strategy.
Additional details are provided in Appendix~{\ref{app:vts-allocation-strategies}}.}

\begin{figure}[t]
\centering
\begin{minipage}[t]{0.32\linewidth}
    \centering
    \includegraphics[width=\linewidth]{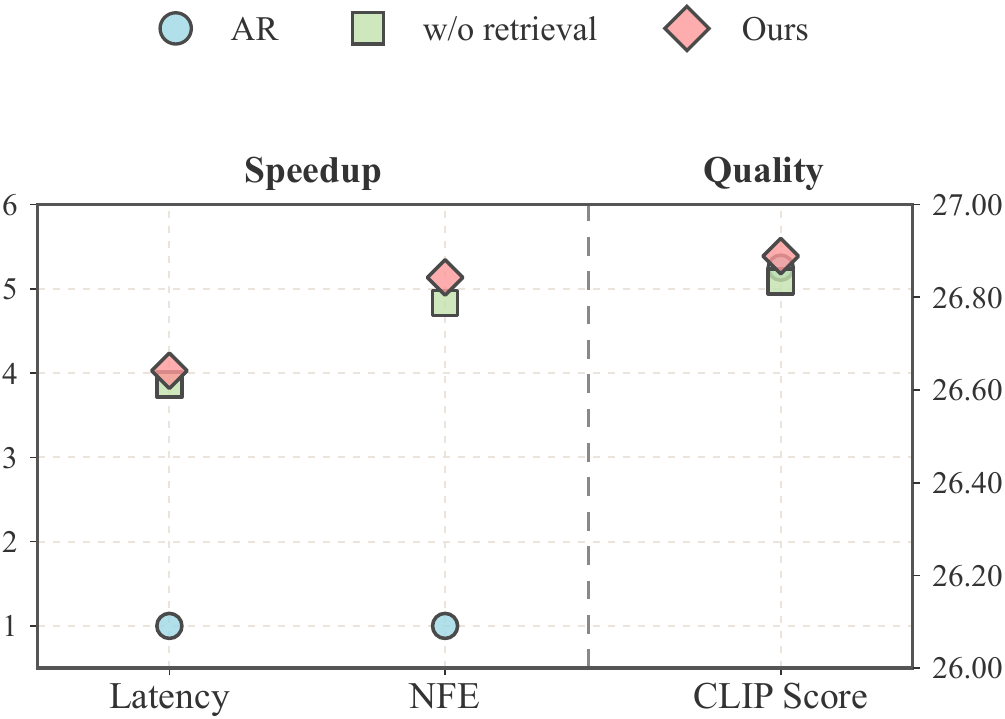}
    \captionof{figure}{Efficiency comparison and retrieval ablation.}
    \label{fig:retrieval-ablation}
\end{minipage}
\hfill
\begin{minipage}[t]{0.32\linewidth}
    \centering
    \includegraphics[width=\linewidth]{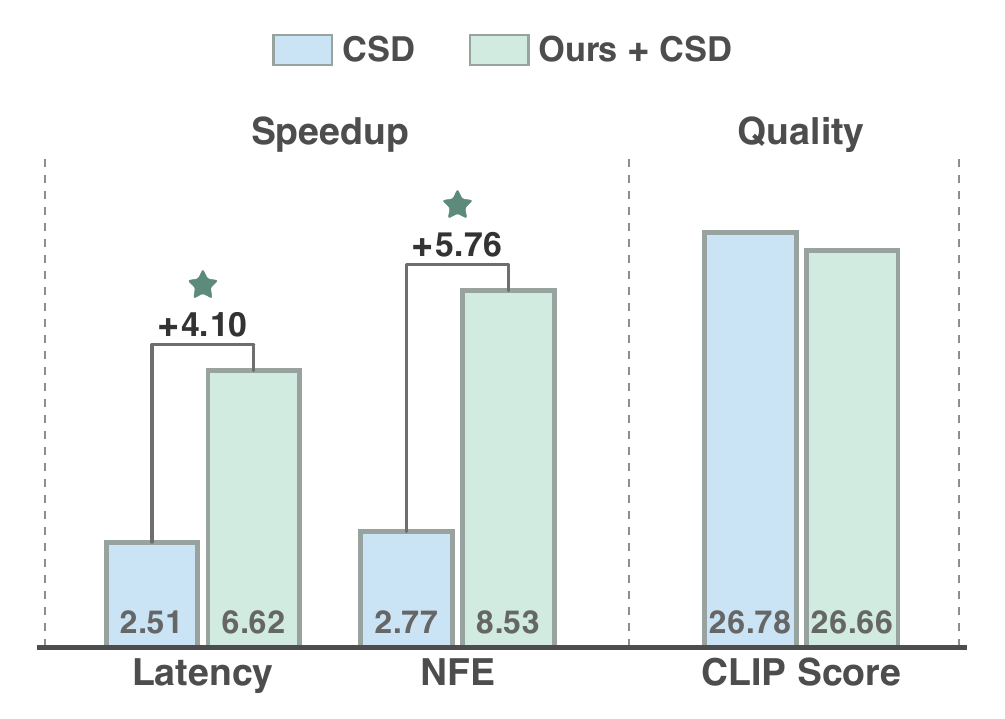}
    \captionof{figure}{Combining FlexJacobi with CSD. Speedups are relative to AR.}
    \label{fig:rq3-csd}
\end{minipage}
\hfill
\begin{minipage}[t]{0.32\linewidth}
    \centering
    \includegraphics[width=\linewidth]{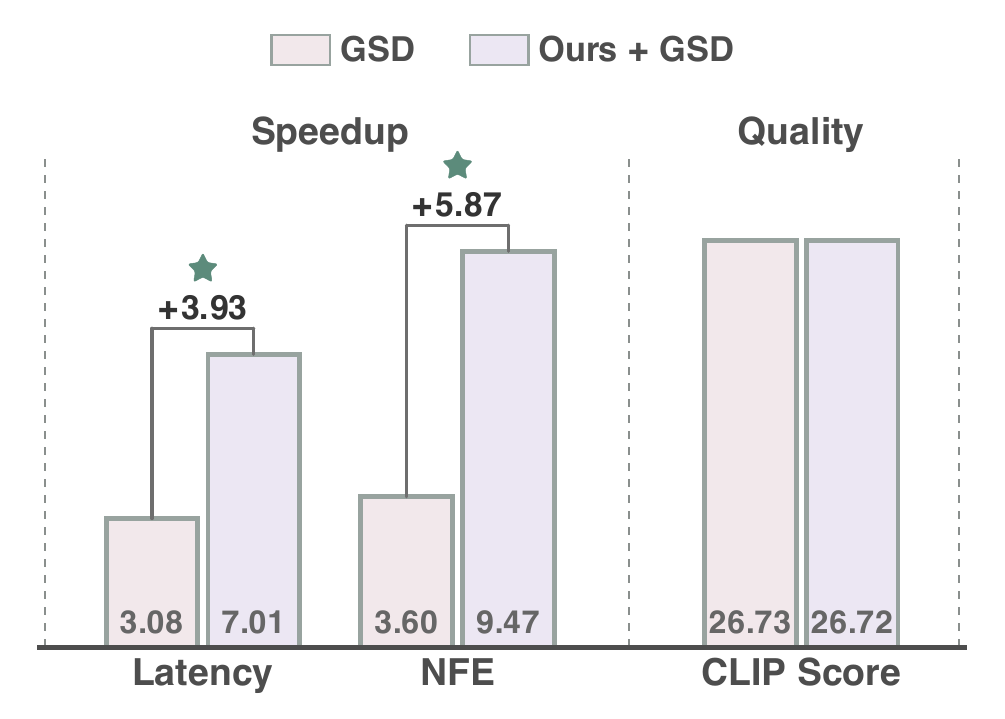}
    \captionof{figure}{Combining FlexJacobi with GSD. Speedups are relative to AR.}
    \label{fig:rq3-gsd}
\end{minipage}
\end{figure}

\paragraph{Context-guided retrieval.}
We further evaluate whether context-guided token selection provides additional gains. As shown in Figure~\ref{fig:retrieval-ablation}, sampling continuation entries from the draft distributions achieves $3.87\times$ latency speedup and $4.83\times$ NFE speedup, while adding context-guided retrieval further improves them to $4.03\times$ and $5.14\times$, respectively. This improvement shows that retrieval provides additional decoding efficiency beyond that obtained from the draft structure alone. Additional ablation studies are provided in Appendix~\ref{sec:hyperparameters} and Appendix~\ref{sec: Additional_retrieval}.
\begin{experimentfindings}
Constructing candidate along the main path uses the fixed verification budget more effectively than the local expansion in SJD-PAC, while context-guided retrieval provides an additional gain in MAT and decoding speed.
\end{experimentfindings}

\Needspace{7\baselineskip}
\subsubsection{Compatibility with relaxed verification}
\researchquestion{Can FlexJacobi be combined with relaxed verification for further acceleration?}
FlexJacobi improves speculative decoding through draft construction, while methods such as CSD~\citep{wang2026csd} and GSD~\citep{so2025gsd} increase verification tolerance through relaxed acceptance rules. This raises a natural question of whether the two directions
provide complementary gains. Therefore, we further examine whether FlexJacobi can be applied to existing relaxed-verification methods in a plug-and-play manner.

Figures~\ref{fig:rq3-csd} and~\ref{fig:rq3-gsd} show the benefits of
combining FlexJacobi with relaxed verification on Lumina-mGPT-7B~\citep{liu2024luminamgpt}
using Parti-Prompts~\citep{yu2022parti}. Both CSD and GSD achieve substantially higher
speedups when equipped with FlexJacobi's draft construction.
The combinations also outperform FlexJacobi alone: CSD provides
an additional $1.64\times$ latency speedup, while GSD provides
$1.74\times$. The corresponding NFE reductions are $1.66\times$
and $1.84\times$. These gains show that the better draft construction remains effective under relaxed acceptance rules.
For generation quality, only a minor decrease in CLIP Score is observed for the combined methods. Compared to CSD and GSD alone, combined methods reduce the CLIP score by only $0.12$ and $0.01$, respectively. These results demonstrate the compatibility of FlexJacobi with relaxed verification methods for further acceleration.
\begin{experimentfindings}
FlexJacobi and relaxed verification are complementary: replacing the verification rule further reduces latency and NFE while causing only small changes in CLIP score.
\end{experimentfindings}

\section{Conclusion}
\label{sec:conclusion}

In this paper, we introduced FlexJacobi, a training-free framework for improving auxiliary-candidate efficiency in multi-candidate SJD. Verification-aware Topology Shaping allocates short continuations along the complete Jacobi path under a fixed budget, while Context-guided Hybrid Drafting combines predictive-context-guided entry selection with cached draft-distribution sampling. Experiments demonstrate that FlexJacobi achieves lower decoding latency and competitive quality with far fewer auxiliary nodes, and remains compatible with relaxed verification, showing that efficient speculation hinges on candidate allocation and construction rather than candidate count alone.

\clearpage
\bibliographystyle{iclr2027_conference}
\begingroup
\microtypesetup{activate=false}
\bibliography{references}
\endgroup

\clearpage
\appendix
\titleformat{\section}{\normalfont\Large\bfseries}{\thesection}{.6em}{}
\titleformat{\subsection}{\normalfont\large\bfseries}{\thesubsection}{.6em}{}
\definecolor{TOCBlue}{RGB}{0,20,115}
\section*{\textcolor{TOCBlue}{\Large Contents}}
\setcounter{tocdepth}{2}

\titlecontents{section}
  [0em]
  {\color{TOCBlue}\bfseries}
  {\thecontentslabel.\enspace}
  {}
  {\hfill\contentspage}

\titlecontents{subsection}
  [1.5em]
  {\color{TOCBlue}}
  {\thecontentslabel.\enspace}
  {}
  {\titlerule*[0.75em]{.}\contentspage}

\startcontents[sections]
\begingroup
\hypersetup{linkcolor=TOCBlue}
\printcontents[sections]{l}{1}{}
\endgroup
\vspace{8mm}

\clearpage
\raggedbottom    
\section{Related work}
\label{sec:related}

\subsection{Autoregressive Image Generation}

Early autoregressive image models factorized the image distribution over pixels and generated them sequentially~\citep{oord2016pixelrnn,oord2016pixelcnn,salimans2017pixelcnnpp,
chen2018pixelsnail,parmar2018imagetransformer,chen2020igpt}. Subsequent approaches adopted a two-stage formulation, using a learned tokenizer~\citep{oord2017vqvae,razavi2019vqvae2,yu2024titok} to compress images into discrete visual codes and a Transformer~\citep{vaswani2017attention} to model the resulting sequence through next-token prediction~\citep{ramesh2021dalle,sun2024llamagen,esser2021vqgan,lee2022rqtransformer}. More recent unified models, including Chameleon~\citep{team2025chameleon}, Emu3~\citep{wang2024emu3}, Lumina-mGPT~\citep{liu2024luminamgpt}, and Janus-Pro~\citep{chen2025januspro}, bring visual understanding and image generation into a common autoregressive framework. Despite advances in visual representation and multimodal training, conventional inference in these models still generates image tokens one at a time. The long visual sequences required for image synthesis therefore entail many successive model evaluations, making decoding latency a persistent bottleneck.

\subsection{Speculative Jacobi Decoding for Image Generation}

Speculative decoding~\citep{leviathan2023speculative,chen2023speculative} accelerates autoregressive generation through lightweight drafting and parallel target-model verification. A draft model proposes multiple tokens that the target model evaluates in a single forward pass. An acceptance-and-resampling procedure preserves the target distribution while allowing multiple tokens to be committed per iteration.

Speculative Jacobi Decoding (SJD)~\citep{teng2025sjd} adapts speculative decoding to autoregressive image generation by reusing previous target-model predictions as draft distributions. It refines a window of tentative tokens in parallel without a separate draft model. Within this framework, SCD~\citep{so2026scd} reduces unnecessary token changes across iterations by coupling successive sampling steps. This increases token reuse while preserving the required sampling marginals.

While SCD improves consistency across drafting iterations, GSD~\citep{so2025gsd} and CSD~\citep{wang2026csd} exploit visual redundancy to relax verification criteria at the verification stage, allowing more draft tokens to be accepted. GSD forms context-dependent token groups and evaluates their aggregated probability mass rather than relying solely on individual token probabilities. CSD uses target-distribution entropy to adapt acceptance relaxation to image content. A total-variation filter restricts relaxation to positions where draft and target distributions are sufficiently aligned. At the same time,  SJD-SV~\citep{zhang2026sjdsv} further accounts for semantic relationships between visual tokens by verifying semantic-aware subsequences instead of individual tokens. These methods improve verification by changing the acceptance criterion or its granularity.

Beyond modifying sampling and relaxing verification, multi-candidate methods change the organization of the draft itself~\citep{cai2024medusa,li2024eagle2,chen2024sequoia,park2025lanternpp}. SJD-PAC~\citep{kang2026sjdpac} constructs a shallow local $K$-ary tree after rejection and extends one path into a long chain; its adaptive continuation mechanism also retains useful unresolved states for subsequent iterations. PathRelax~\citep{lei2026pathrelax} explores parallel Jacobi paths and shares probability mass among sibling candidates for relaxed verification. However, the local expansion pattern in SJD-PAC and the per-level capacity constraints in PathRelax prescribe where candidate coverage is available. 




\section{Additional Experimental Details}
\label{app:experimental-details}

\subsection{Models and Benchmarks}
We conduct experiments on two autoregressive text-to-image models, Lumina-mGPT~\citep{liu2024luminamgpt} and Janus-Pro~\citep{chen2025januspro}, generating images at resolutions of $768\times768$ and $384\times384$ pixels, respectively. We evaluate both models on the MS-COCO 2017 validation set~\citep{lin2014coco} and the standard PartiPrompts benchmark~\citep{yu2022parti}. MS-COCO provides natural images paired with human-annotated captions, covering diverse objects, scenes, and compositional relationships. PartiPrompts complements this evaluation with prompts spanning semantic categories, attributes, spatial relationships, and compositional concepts. For each model, all compared decoding methods use the same pretrained checkpoint, image resolution, and sampling configuration to ensure a fair comparison.

\subsection{Baselines}
We compare with six training-free speculative Jacobi decoding methods: SJD~\citep{teng2025sjd},
GSD~\citep{so2025gsd}, CSD~\citep{wang2026csd},
SCD~\citep{so2026scd}, 
PathSpec~\citep{lei2026pathrelax} and SJD-PAC~\citep{kang2026sjdpac}.
These baselines cover both chain-based and tree-structured drafting, as well as standard and relaxed acceptance rules. We use the officially released implementations and follow the best-performing configurations reported in the corresponding papers. Here, we provide detailed descriptions of the baselines evaluated in our experiments.
\begin{itemize}
    \item \textbf{AR (Autoregressive Decoding)} samples each token directly from the target model conditioned on the generated prefix. It produces one token per forward pass without speculative drafting. This is the reference decoding procedure for measuring latency and NFE speedups.

    \item \textbf{SJD (Speculative Jacobi Decoding)} combines parallel Jacobi refinement with speculative verification. It reuses predictions from previous target-model evaluations as draft distributions without requiring a separate draft model. A single forward pass evaluates the current draft window. Verification commits the accepted prefix while the remaining positions are updated for subsequent iterations.

    \item \textbf{GSD (Grouped Speculative Decoding)} relaxes token-level verification by comparing the aggregated probability mass of token groups. Groups are formed dynamically from the current token probabilities. Embedding-distance and probability-difference thresholds exclude unsuitable group members. This group-based acceptance rule increases acceptance of alternative visual tokens within a training-free Jacobi decoding framework.

    \item \textbf{CSD (Content-aware Speculative Decoding)} adapts token acceptance to image content through entropy-based probability relaxation. It applies stronger relaxation in smooth regions with higher target-distribution entropy to reduce redundant computation. A distribution alignment filter enables relaxation only when the total variation distance between draft and target distributions falls below a threshold. On rejection, it retains residual resampling to minimize total-variation deviation from the target distribution under the relaxed acceptance rule.

    \item \textbf{SCD (Speculative Coupled Decoding)} reduces unnecessary token changes across successive Jacobi iterations through coupled sampling. The method considers maximal coupling and Gumbel coupling to increase token reuse without changing the required sampling marginals. This improves the consistency of consecutive draft contexts. Standard speculative verification is retained to preserve the target distribution.

    \item \textbf{PathSpec} extends single-chain SJD to multiple candidate paths sharing a committed prefix. Its PathExplore component evaluates these paths using tree attention and selects the longest accepted prefix. The framework also introduces PathRelax for cross-path relaxed verification. This component adjusts acceptance through probability sharing among sibling candidates with the same parent prefix.

    \item \textbf{SJD-PAC} addresses frequent early rejections in SJD through proactive drafting and adaptive continuation. Proactive drafting constructs a shallow local candidate tree after rejection and extends one path into a long chain. Adaptive continuation applies acceptance checks to the remaining uncommitted positions to retain reusable tokens rather than independently resampling all of them.
    These updates prepare the next draft without committing additional output in the current iteration.
\end{itemize}

\subsection{Evaluation Metrics}
\label{app:evaluation-metrics}

We evaluate FlexJacobi in terms of decoding efficiency and generation quality. The metrics used in our experiments are described below.

\paragraph{Decoding efficiency.}
We report decoding latency and the number of function evaluations. MAT is additionally used to evaluate auxiliary-candidate efficiency in the ablation study.

\begin{itemize}
    \item \textbf{Latency} measures the average autoregressive decoding time per image in seconds. It excludes the subsequent conversion of visual tokens into pixels. This metric evaluates the actual decoding time required by each method. Lower latency indicates faster decoding.

    \item \textbf{NFE (Number of Function Evaluations)} measures the average number of sequential target-model forward steps required to generate an image. Unlike latency, NFE measures the number of evaluations rather than their execution time. A lower NFE indicates that generation requires fewer sequential decoding steps.

    \item \textbf{MAT (Mean Accepted Tokens)} measures the average number of tokens committed per verification step. It evaluates the extent to which draft candidates contribute to the generated sequence. A higher MAT indicates that more tokens are committed in each verification step.
\end{itemize}

For latency and NFE, speedup is calculated as the ratio of the standard AR baseline value to that of the evaluated method.

\paragraph{Generation quality.}
We assess text--image alignment using CLIP Score and compare image distributions using FID.

\begin{itemize}
    \item \textbf{CLIP Score} measures the semantic alignment between generated images and their corresponding text prompts. We use the ViT-L/14 CLIP model~\citep{radford2021clip} to extract image and text embeddings. Their cosine similarity provides the alignment score. We report CLIP Score on both MS-COCO 2017 and PartiPrompts. Higher scores indicate better alignment between the generated images and the prompts.

    \item \textbf{FID (Fr\'echet Inception Distance)}~\citep{heusel2017fid} measures the discrepancy between generated and real image
    distributions in the Inception feature space~\citep{szegedy2016inception}. We evaluate FID on MS-COCO 2017 using real images from the validation set as the reference. Lower FID indicates that the generated image distribution is closer to the reference distribution.
\end{itemize}

Since PartiPrompts does not provide ground-truth images, we report only CLIP Score for this benchmark.

\subsection{Implementation details}
{In the main evaluation, we generate one image per prompt for each method,
using 5,000 prompts from the MS-COCO 2017 validation set and 1,632 from PartiPrompts.
We assign each prompt a distinct random seed and use the same prompt--seed pairs across all methods.}
All experiments are conducted on NVIDIA RTX 4090 GPU. For Lumina-mGPT-7B, we use top-$k$ sampling with $k=2000$, a temperature of $1.0$, and a Classifier-Free Guidance (CFG)~\citep{ho2022cfg,gafni2022makeascene} scale of $3$. For Janus-Pro-7B, we follow its default generation configuration with a CFG scale of $5$. We set the same total draft-node budget to $B=64$ for these two models. Considering the different generation regimes of the two models, we use separate tree configurations for long- and short-context generation. For Lumina-mGPT, which represents the long-context setting with 2,357 NFEs
under standard AR decoding, For Lumina-mGPT, we use a main candidate path of length $L=46$ and $R=18$ auxiliary candidate nodes, with $C=2$ and $K=3$. For Janus-Pro, we set $L=24$ and $R=40$, with $C=4$ and $K=7$.

{We set the retrieval temperature to $\tau=0.05$ for both models to control cosine-similarity weighting.
For Lumina-mGPT, we retrieve from committed image tokens in the preceding two rows and the already committed tokens in the current row.
For Janus-Pro, which uses a lower-resolution $24\times24$ token grid, we retrieve from all previously committed image tokens.}

\section{Additional Experimental Results}

\begin{figure}[htbp]
    \captionsetup[subfigure]{justification=centering,singlelinecheck=false}
    \centering
    \begin{subfigure}[t]{0.32\linewidth}
        \centering
        \includegraphics[width=\linewidth]{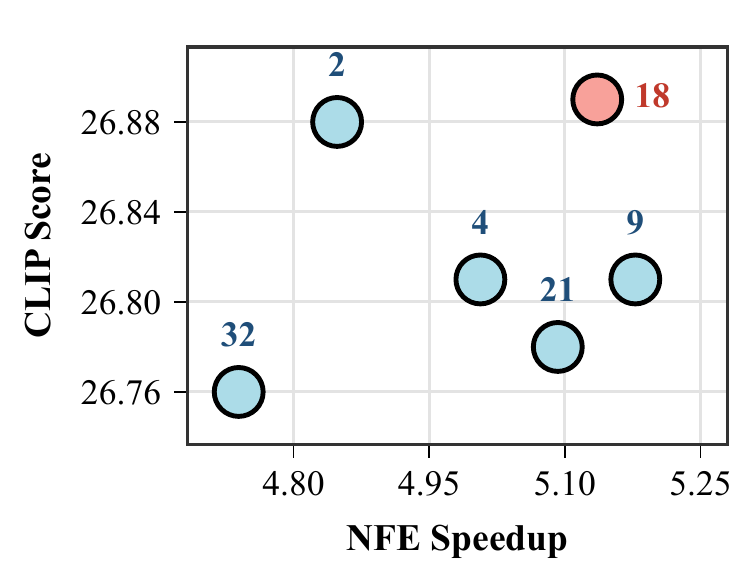}
        \caption{The number of auxiliary nodes R}
        \label{fig:hyperparameters_R_nfe}
    \end{subfigure}
    \hfill
    \begin{subfigure}[t]{0.32\linewidth}
        \centering
        \includegraphics[width=\linewidth]{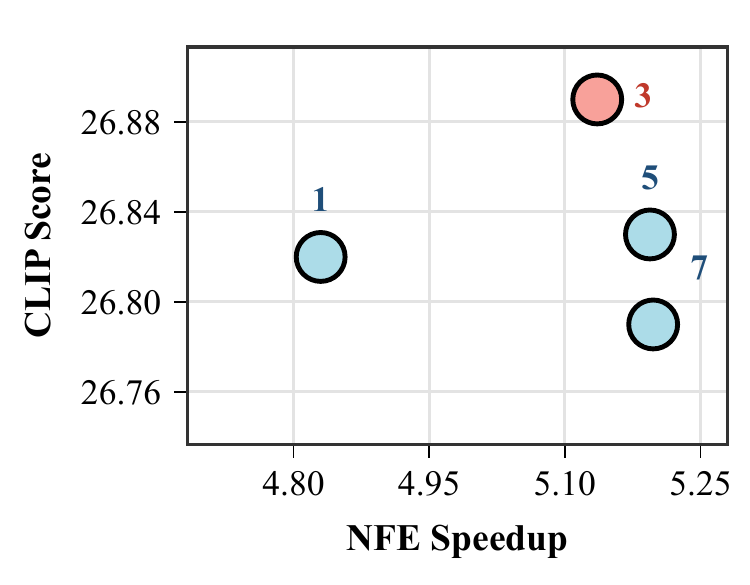}
        \caption{The maximum number of continuations per position K}
        \label{fig:hyperparameters_K_nfe}
    \end{subfigure}
    \hfill
    \begin{subfigure}[t]{0.32\linewidth}
    \centering
        \includegraphics[width=\linewidth]{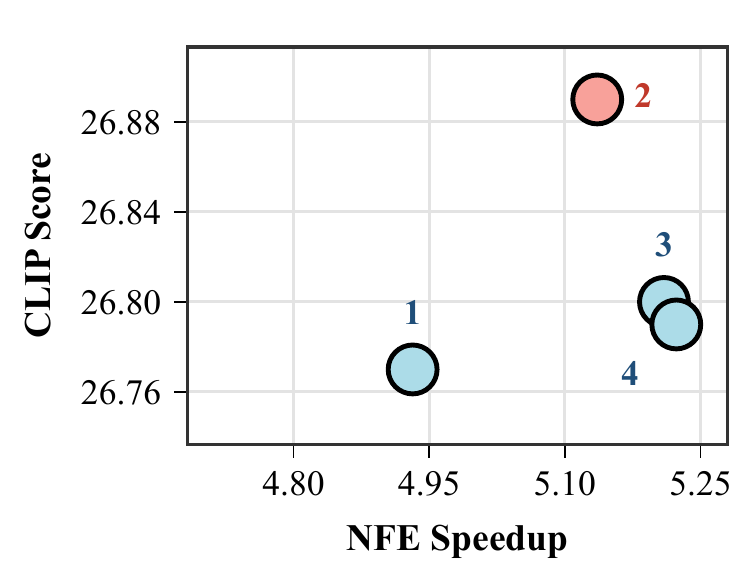}
        \caption{The continuation length C}
        \label{fig:hyperparameters_C_nfe}
    \end{subfigure}
    \caption{Hyperparameter ablation of \textbf{FlexJacobi} on Lumina-mGPT: (a) the number of auxiliary nodes R, (b) the maximum number of continuations per position K, and (c) the continuation length C. The red one is the default setting. }
    \label{fig:hyerparameters}
\end{figure}

\subsection{Effect of hyperparameters}
\label{sec:hyperparameters}
\paragraph{Auxiliary-node budget $R$.}
We vary $R$ under a fixed total budget of $B=64$, with the main-path length set to $L=B-R$. Figure~\ref{fig:hyperparameters_R_nfe} shows that NFE speedup initially increases with $R$ but declines at larger budgets. A small auxiliary budget provides few alternatives when a main-path token is rejected. Increasing $R$ provides more opportunities to continue verification along auxiliary paths. However, further increasing $R$ shortens the main path while offering limited additional gains in accepted length. This trend suggests a trade-off between main-path length and the number of auxiliary candidates.

\paragraph{Maximum continuations per position $K$.}
With the auxiliary budget $R$ and continuation length $C$ fixed, increasing $K$ allows more auxiliary continuations to be allocated to the same main-path position, providing additional alternatives when verification encounters a rejection. The improvement gradually saturates as $K$ increases. Since the total number of continuations is bounded by the fixed auxiliary budget, a larger $K$ mainly permits more candidates to concentrate at individual positions rather than increasing the overall candidate capacity. As more alternatives are already available at a position, additional continuations provide diminishing marginal benefits in extending the accepted sequence. This trend is shown in Figure~\ref{fig:hyperparameters_K_nfe}.

\paragraph{Continuation length $C$.}
With the auxiliary budget $R$ fixed, increasing $C$ allows each auxiliary continuation to support a longer accepted sequence once its entry candidate is accepted. The improvement, however, gradually saturates as $C$ increases. A longer continuation consumes more auxiliary nodes, reducing the number of continuations that can be distributed along the main path. Moreover, deeper continuation tokens contribute only when all preceding tokens on the same branch are accepted, resulting in progressively smaller marginal benefits. This trade-off between continuation depth and the distribution of auxiliary continuations explains the observed saturation at larger $C$. This behavior is illustrated in Figure~\ref{fig:hyperparameters_C_nfe}.

The default configuration $(R,K,C)=(18,3,2)$ achieves NFE speedup close to the highest values in all three sweeps. It also obtains the highest observed CLIP Score. We retain this configuration for its balance between decoding efficiency and generation quality.

\begin{figure}[htbp]
    \centering
    \includegraphics[width=0.5\linewidth]{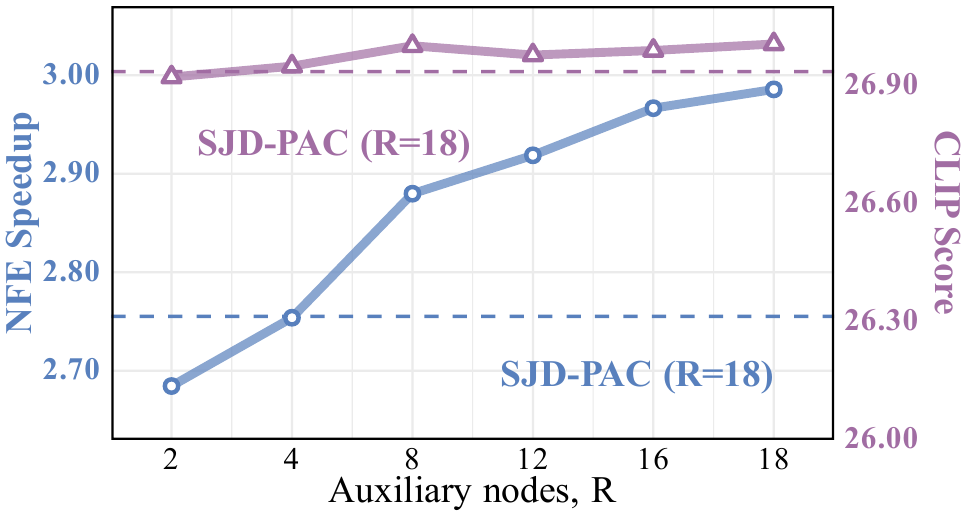}
    \caption{Effect of the auxiliary-node budget with a fixed main path for Janus-Pro 7B. Dashed lines denote the SJD-PAC configuration.}
    \label{fig:draft—janus-pro}
\end{figure}

\subsection{Additional Ablations on Draft Construction}
\label{sec: Additional_construction}
We further evaluate the auxiliary-node budget $R$ on Janus-Pro-7B while keeping the main path fixed. Figure~\ref{fig:draft—janus-pro} shows the same trend observed on Lumina-mGPT: FlexJacobi matches SJD-PAC with substantially fewer auxiliary nodes and surpasses it as the budget increases, while the CLIP Score remains stable. This consistent behavior across the two models further validates the effectiveness of our draft structure in utilizing auxiliary candidates more efficiently.

\subsection{Additional Ablations on retrieval}
\label{sec: Additional_retrieval}
\begin{table}[t]
\centering
\caption{Ablation of retrieval and candidate-sampling strategies on Lumina-mGPT-7B using Parti-Prompts.}
\label{tab:retrieval-sampling-ablation}
\small
\setlength{\tabcolsep}{8pt}
\renewcommand{\arraystretch}{1.10}
\begin{tabular*}{\linewidth}{@{\extracolsep{\fill}}lcccc@{}}
\toprule
\textbf{Method} & \textbf{Latency}$\downarrow$ & \textbf{NFE}$\downarrow$ & \textbf{MAT}$\uparrow$ & \textbf{CLIP-Score}$\uparrow$ \\
\midrule
ours+Retrieval
    & 16.99 & 458.94 & 5.02 & 26.89 \\
ours+Uniform local-history sampling
    & 16.57 & 442.53 & 5.20 & 26.44 \\
ours+Q-sampling
    & 17.71 & 487.95 & 4.72 & 26.83 \\
\bottomrule
\end{tabular*}
\end{table}

We further compare three candidate-construction strategies under the same 64-node budget and identical topology, verification procedure, and main-path update rule. \textit{Retrieval} uses hidden-state similarity to rank historical candidates, \textit{Uniform local-history sampling} uniformly samples distinct historical image tokens from the same causally valid local-history region without similarity ranking, and \textit{Q-sampling} samples side-branch heads directly from the draft distribution without retrieval. The key comparison is between \textit{ours+Retrieval} and \textit{ours+Uniform local-history sampling}: both use the same causally valid local-history region, while the former ranks historical image tokens by hidden-state similarity and the latter samples them uniformly without similarity ranking. Although uniform local-history sampling provides a modest speedup, its CLIP score drops substantially to 26.44. In contrast, the retrieval variant achieves a CLIP score essentially on par with Q-sampling. Table~\ref{tab:retrieval-sampling-ablation} shows that hidden-state retrieval is important for selecting semantically aligned candidates and preserving the image quality.

\subsection{Additional Qualitative Results}
\label{sec: Additional Qualitative Results}
\begin{figure}
    \centering
    \includegraphics[width=\linewidth]{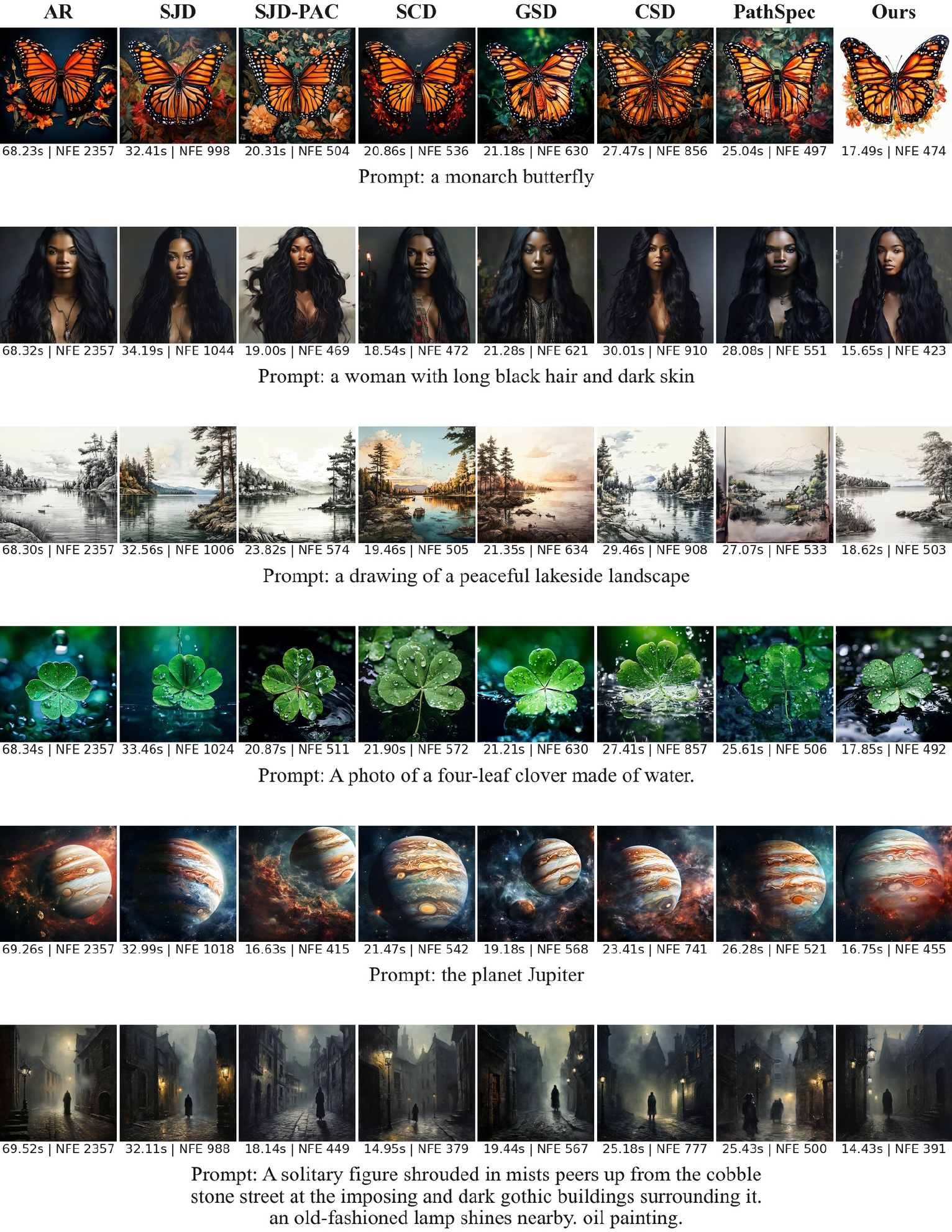}
    \caption{More qualitative comparison on PartiPrompts using Lumina-mGPT}
    \label{fig:luminamgpt-parti-appendix}
\end{figure}

\begin{figure}
    \centering
    \includegraphics[width=\linewidth]{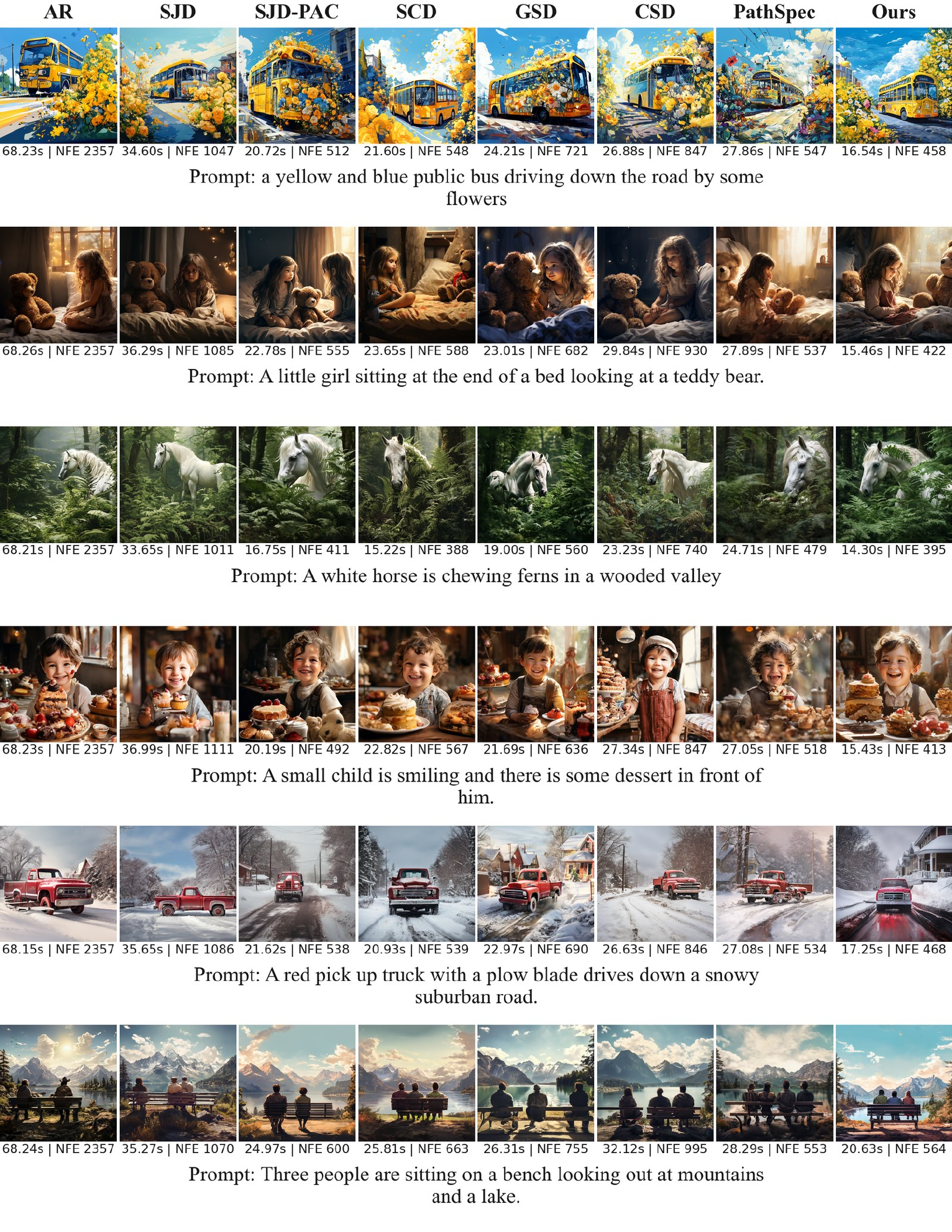}
    \caption{More qualitative comparison on MS-COCO2017 using Lumina-mGPT}
    \label{fig:luminamgpt-coco-appendix}
\end{figure}

\begin{figure}
    \centering
    \includegraphics[width=\linewidth]{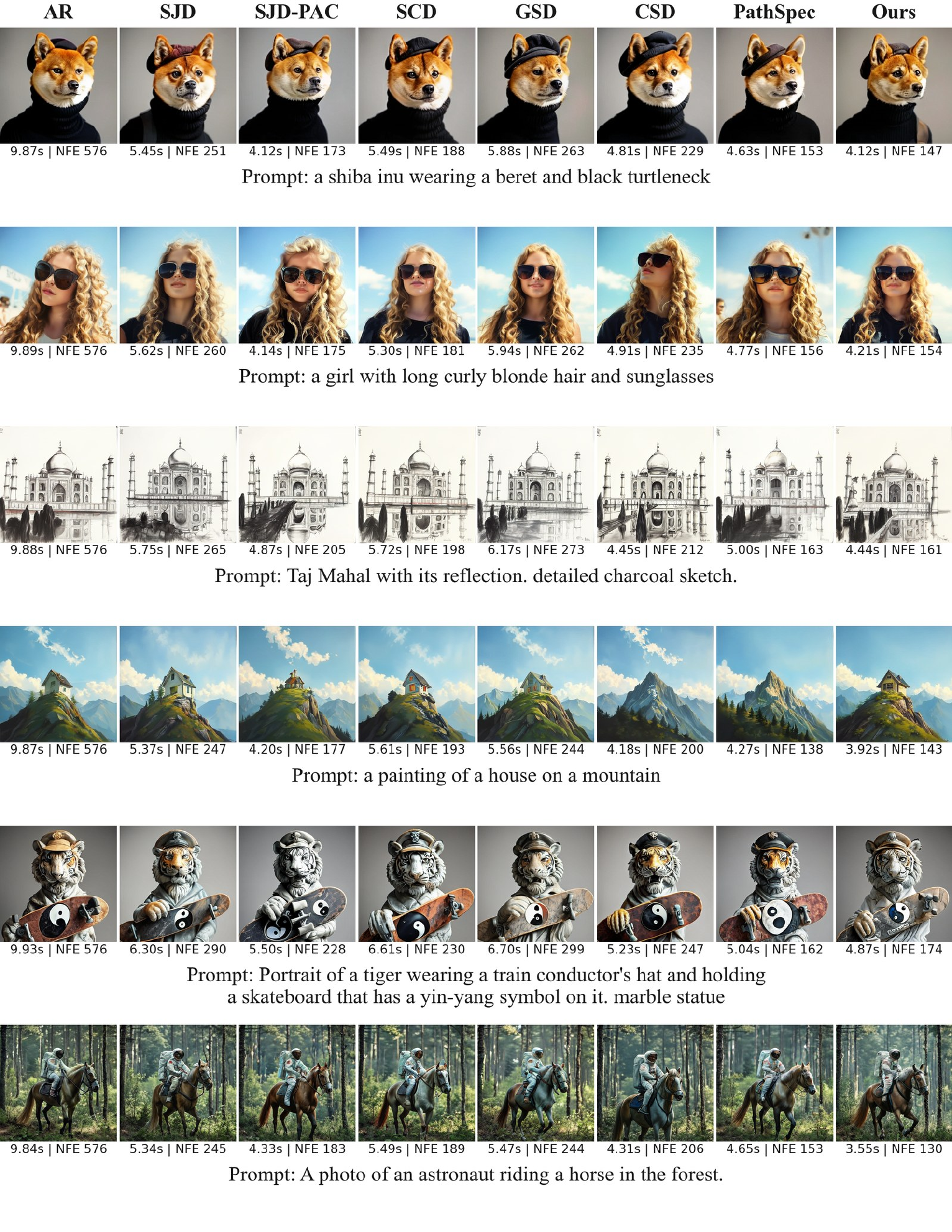}
    \caption{More qualitative comparison on PartiPrompts using Janus-Pro 7B}
    \label{fig:/janus-pro-parti-appendix}
\end{figure}

\begin{figure}
    \centering
    \includegraphics[width=\linewidth]{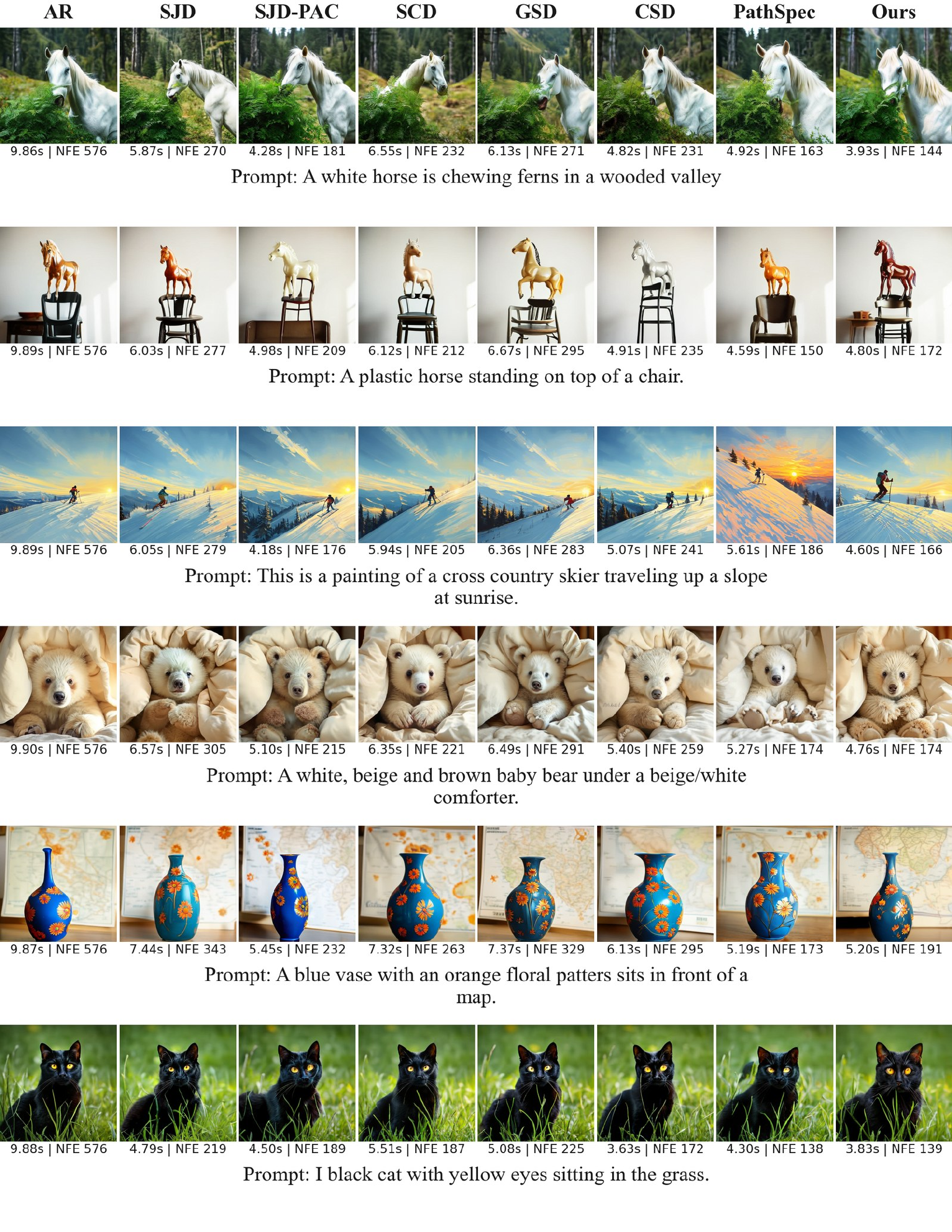}
    \caption{More qualitative comparison on MS-COCO2017 using Janus-Pro 7B}
    \label{fig:/janus-pro-coco-appendix}
\end{figure}

We provide additional qualitative comparisons to complement the results in the main text. Figures~\ref{fig:luminamgpt-parti-appendix}--\ref{fig:/janus-pro-coco-appendix} show more generated samples under the same prompts across different decoding methods.

\begingroup
\subsection{Fine-grained Image Quality Evaluation}
\label{app:fine-grained-quality}
To better evaluate the quality of the generated images, we use two additional metrics,
VQAScore and TIFA. Specifically, we use them as follows.
\begin{itemize}
  \setlength{\itemsep}{2pt}
  \item \textbf{VQAScore}~\citep{lin2024vqascore}
  evaluates overall text--image alignment, assessing whether the generated image
  faithfully reflects the scene and content described in the user's prompt.
  \item \textbf{TIFA}~\citep{hu2023tifa}
  evaluates fine-grained text--image faithfulness by checking whether the generated
  image correctly depicts the objects, attributes, counts, and spatial relationships
  specified in the prompt.
\end{itemize}

Table~\ref{tab:fine-grained-quality} reports the results for Lumina-mGPT on
PartiPrompts and MS-COCO 2017.
FlexJacobi achieves the lowest decoding latency on both benchmarks while
maintaining competitive image quality. On PartiPrompts, it also obtains the
highest VQAScore and TIFA scores, demonstrating strong text--image alignment
and fine-grained generation quality. \textbf{Overall, these results demonstrate
that FlexJacobi achieves a favorable trade-off between decoding efficiency and
fine-grained generation quality.}
\endgroup

\begin{table}[H]
\centering
\caption{Decoding efficiency and fine-grained image quality of Lumina-mGPT on PartiPrompts and MS-COCO 2017. Within each benchmark, \textbf{bold} and
\underline{underlining} denote the best and second-best values among the lossy methods.
Ties at the displayed precision share a rank.}
\label{tab:fine-grained-quality}
\small
\setlength{\tabcolsep}{4pt}
\renewcommand{\arraystretch}{1.08}
\begin{tabularx}{\linewidth}{@{}ll*{4}{>{\centering\arraybackslash}X}@{}}
\toprule
\multirow{2}{*}{\textbf{Type}} & \multirow{2}{*}{\textbf{Method}} &
\multicolumn{2}{c}{\textbf{Decoding efficiency}} & \multicolumn{2}{c}{\textbf{Image quality}}\\
\cmidrule(lr){3-4}\cmidrule(lr){5-6}
& & \textbf{Latency (s)}$\downarrow$ & \textbf{NFE}$\downarrow$ &
\textbf{VQAScore}$\uparrow$ & \textbf{TIFA}$\uparrow$ \\
\midrule
\multicolumn{6}{@{}l}{\textbf{PartiPrompts}} \\
\multirow{1}{*}{\textit{Lossless}} & SJD-PAC & 21.21 & 518.96 & 0.747 & 0.809 \\
\cmidrule(lr){1-6}
\multirow{4}{*}{\textit{Lossy}} & CSD & 27.22 & 851.25 & \underline{0.750} & \underline{0.805} \\
 & GSD & \underline{22.22} & 654.58 & \underline{0.750} & 0.804 \\
 & PathSpec & 26.88 & \underline{524.88} & 0.747 & 0.801 \\
 & \textbf{FlexJacobi (Ours)} & \textbf{16.99} & \textbf{458.94} & \textbf{0.754} & \textbf{0.812} \\
\midrule
\multicolumn{6}{@{}l}{\textbf{MS-COCO 2017}} \\
\multirow{1}{*}{\textit{Lossless}} & SJD-PAC & 22.20 & 542.25 & 0.811 & 0.832 \\
\cmidrule(lr){1-6}
\multirow{4}{*}{\textit{Lossy}} & CSD & 28.45 & 888.85 & 0.808 & \textbf{0.832} \\
 & GSD & \underline{23.08} & 678.59 & \textbf{0.811} & \underline{0.831} \\
 & PathSpec & 27.70 & \underline{539.35} & 0.807 & 0.824 \\
 & \textbf{FlexJacobi (Ours)} & \textbf{17.80} & \textbf{480.18} & \underline{0.810} & \underline{0.831} \\
\bottomrule
\end{tabularx}
\end{table}

\begingroup
\subsection{Further Empirical Evidence for VTS}
\label{app:vts-allocation-strategies}

We compare the decoding efficiency of VTS with that of four alternative allocation strategies. We also examine whether side-branch entries with higher VTS priority scores are accepted more often during verification.

\paragraph{(1) Comparison of Allocation Strategies.}
We vary the allocation strategy while holding the total draft-node budget, main-path length, continuation length, entry construction, and verification procedure fixed.
\begin{itemize}
  \setlength{\itemsep}{2pt}
  \item \textbf{Uniform} distributes auxiliary continuations evenly along the main path.
  \item \textbf{Random} assigns auxiliary continuations at random to valid attachment positions.
  \item \textbf{Local-prob} uses only \(m_i^k\), the local draft probability of the \(k\)-th alternative at position \(i\), omitting the prefix-support term in VTS.
  \item \textbf{Entropy} ranks candidate slots by \(H(q_i)m_i^k\), where \(H(q_i)\) is the entropy of the draft distribution at position \(i\). This score favors alternatives at positions with higher draft uncertainty.
\end{itemize}

\begin{table}[H]
\caption{Decoding latency and NFE across allocation strategies. Within each row, the best result is in \textbf{bold} and the second best is \underline{underlined}.}
\label{tab:vts-allocation-strategies}
\centering\small
\setlength{\tabcolsep}{2.5pt}
\renewcommand{\arraystretch}{1.16}
\begin{tabular*}{\linewidth}{@{\extracolsep{\fill}}llccccc@{}}
\toprule
\textbf{Model} & \textbf{Metric} & \textbf{VTS (ours)} & \textbf{Uniform} & \textbf{Random} & \textbf{Local-prob} & \textbf{Entropy} \\
\midrule
\multirow{2}{*}{Janus-Pro-7B}
 & Latency (s) \(\downarrow\) & \textbf{4.535} & \underline{5.522} & 5.820 & 5.827 & 5.789 \\
 & NFE \(\downarrow\)         & \textbf{164.85} & 212.55 & 207.43 & 208.31 & \underline{206.70} \\
\midrule
\multirow{2}{*}{Lumina-mGPT}
 & Latency (s) \(\downarrow\) & \textbf{17.018} & \underline{19.515} & 20.147 & 20.293 & 20.336 \\
 & NFE \(\downarrow\)         & \textbf{458.91} & 533.76 & \underline{526.87} & 530.11 & 529.75 \\
\bottomrule
\end{tabular*}
\end{table}

As shown in Table~\ref{tab:vts-allocation-strategies}, VTS consistently achieves the lowest latency and NFE across both models, outperforming all four alternative allocation strategies. Notably, Uniform achieves the lowest latency among the alternatives despite requiring more NFEs, as its fixed topology avoids the overhead of dynamic node allocation. Nevertheless, VTS further reduces both latency and NFE compared with Uniform, demonstrating that its more effective allocation of auxiliary nodes outweighs the additional topology construction overhead.

\paragraph{(2) Relationship Between VTS Priority and Side-Branch Acceptance.}
We group side-branch entries into five equal-sized groups by VTS priority, from the lowest-scoring 20\% (Q1) to the highest-scoring 20\% (Q5). We then measure the fraction of entries accepted during verification within each group.

\begin{table}[H]
\caption{Side-branch entry acceptance rate (\%) by VTS-priority quintile.}
\label{tab:vts-priority-acceptance}
\centering\small
\setlength{\tabcolsep}{2.5pt}
\renewcommand{\arraystretch}{1.16}
\begin{tabular*}{\linewidth}{@{\extracolsep{\fill}}lccccc@{}}
\toprule
\textbf{Model} & \textbf{Q1} & \textbf{Q2} & \textbf{Q3} & \textbf{Q4} & \textbf{Q5} \\
& Lowest 20\% & 20--40\% & 40--60\% & 60--80\% & Highest 20\% \\
\midrule
Lumina-mGPT & 26.6 & 28.1 & 29.4 & 31.4 & 33.1 \\
Janus-Pro-7B & 20.2 & 23.1 & 24.4 & 25.5 & 26.7 \\
\bottomrule
\end{tabular*}
\end{table}

As shown in Table~\ref{tab:vts-priority-acceptance}, the actual side-branch acceptance rate increases consistently with VTS priority across all five groups on both models. This positive association indicates that higher VTS priority scores tend to correspond to auxiliary candidates with higher acceptance probabilities, providing empirical support for the proposed VTS scoring criterion.

Together, the decoding efficiency gains and the higher acceptance rates observed in higher-priority groups support using the VTS score to select positions for auxiliary continuations.
\endgroup

\begingroup
\Needspace{15\baselineskip}
\subsection{Multi-Seed Evaluation}
\label{app:multi-seed-evaluation}

To assess how decoding efficiency and image quality vary with the random seed, we repeated the evaluation of Lumina-mGPT on MS-COCO 2017 with two additional seed configurations. Table~\ref{tab:multi-seed} reports the mean and standard deviation across the three runs.

\begin{table}[H]
\caption{Multi-seed results for Lumina-mGPT on MS-COCO 2017 (mean \(\pm\) standard deviation). Within the lossy methods, \textbf{bold} and \underline{underlining} mark the best and second-best means for each metric, respectively.}
\label{tab:multi-seed}
\centering
\fontsize{7.6}{9.5}\selectfont
\setlength{\tabcolsep}{0.8pt}
\renewcommand{\arraystretch}{1.16}
\begin{tabular*}{\linewidth}{@{\extracolsep{\fill}}lcccccc@{}}
\toprule
\textbf{Method} & \textbf{Latency (s)}\(\downarrow\) & \textbf{NFE}\(\downarrow\) & \textbf{FID}\(\downarrow\) & \textbf{CLIP Score}\(\uparrow\) & \textbf{VQAScore}\(\uparrow\) & \textbf{TIFA}\(\uparrow\) \\
\midrule
\multicolumn{7}{@{}l}{\textit{Lossless}} \\
AR & 68.536\,\(\pm\)\,0.092 & 2357.000\,\(\pm\)\,0.000 & 29.471\,\(\pm\)\,0.152 & 26.337\,\(\pm\)\,0.004 & 0.8104\,\(\pm\)\,0.0007 & 0.8343\,\(\pm\)\,0.0012 \\
SJD-PAC & 22.202\,\(\pm\)\,0.009 & 542.474\,\(\pm\)\,0.383 & 29.721\,\(\pm\)\,0.152 & 26.325\,\(\pm\)\,0.012 & 0.8117\,\(\pm\)\,0.0011 & 0.8318\,\(\pm\)\,0.0007 \\
\midrule
\multicolumn{7}{@{}l}{\textit{Lossy}} \\
CSD & 28.459\,\(\pm\)\,0.062 & 888.894\,\(\pm\)\,0.475 & \underline{31.237\,\(\pm\)\,0.053} & \underline{26.243\,\(\pm\)\,0.022} & 0.8103\,\(\pm\)\,0.0023 & \textbf{0.8326\,\(\pm\)\,0.0003} \\
GSD & \underline{23.050\,\(\pm\)\,0.043} & 678.165\,\(\pm\)\,0.572 & 32.525\,\(\pm\)\,0.265 & 26.230\,\(\pm\)\,0.029 & \textbf{0.8114\,\(\pm\)\,0.0010} & 0.8315\,\(\pm\)\,0.0003 \\
PathSpec & 27.569\,\(\pm\)\,0.115 & \underline{539.177\,\(\pm\)\,0.186} & 39.846\,\(\pm\)\,0.291 & 25.897\,\(\pm\)\,0.012 & 0.8061\,\(\pm\)\,0.0008 & 0.8246\,\(\pm\)\,0.0020 \\
\textbf{FlexJacobi (Ours)} & \textbf{17.779\,\(\pm\)\,0.036} & \textbf{480.212\,\(\pm\)\,0.042} & \textbf{30.525\,\(\pm\)\,0.318} & \textbf{26.252\,\(\pm\)\,0.028} & \underline{0.8110\,\(\pm\)\,0.0008} & \underline{0.8318\,\(\pm\)\,0.0011} \\
\bottomrule
\end{tabular*}
\end{table}

Across three runs, FlexJacobi achieves an average FID of \(30.525 \pm 0.318\), with the lowest mean FID and highest mean CLIP Score among lossy decoding methods. Its VQAScore and TIFA are also among the strongest for lossy methods, and all additional quality metrics remain close to those of the lossless SJD-PAC baseline. Overall, FlexJacobi achieves a favorable speed--quality trade-off while maintaining strong fine-grained generation quality.
\endgroup

\section{Algorithm}
\label{app:algorithm}
\begin{algorithm}[H]
\caption{FlexJacobi}
\label{alg:FlexJacobi}
\small
\algrenewcommand{\algorithmicrequire}{\textbf{Input:}}
\begin{algorithmic}[1]
\Require Root $a$, updated main candidate path $z$, draft distributions $q$,
         queries $\tilde h$, retrieval bank $\mathcal B$
\Require Auxiliary-node budget $R$, maximum continuations per position $K$,
         continuation length $C$

\State $L\gets |z|$; $\mathcal T\gets(a,z_1,\ldots,z_L)$
\State $K_i\gets0$, $i=1,\ldots,L$
       \Comment{Auxiliary continuations allocated at position $i$}
\State $(m_i^0,\ldots,m_i^K)\gets\Call{TopProb}{q_i,K+1}$, $\forall i$
       \Comment{Largest probabilities, descending}
\State $\log s_i^k\gets
       \sum_{j=1}^{i-1}\log m_j^0+\log m_i^k$,
       $1\leq i\leq L$, $1\leq k\leq K$
\State $\mathcal A\gets\Call{Sort}{\log s_i^k}$
       \Comment{Pairs $(i,k)$ by descending finite score}

\For{$(i,k)\in\mathcal A$}
    \If{$R=0$}
        \State \textbf{break}
    \EndIf
    \State $\mathcal T\gets
           \Call{AttachChain}{\mathcal T,i,\min(C,R)}$
           \Comment{Branch from the parent of $z_i$}
    \State $K_i\gets K_i+1$; $R\gets R-\min(C,R)$
\EndFor

\For{$i=1,\ldots,L$ with $K_i>0$}
    \State $w_i\gets
           \Call{Retrieval}{i,\tilde h_i,\mathcal B}$
           \Comment{Local retrieval and token voting}
    \State $Y_i\gets
           \Call{SelectCandidates}{w_i,q_i,z_i,K_i}$
           \Comment{Rank by $w_i$; sample to fill $K_i$}
    \Statex \Comment{Exclude $z_i$, duplicates}
    \For{$k=1,\ldots,K_i$}
        \State $y_i^{(i,k)}\gets Y_i[k]$
               \Comment{First token of this continuation}
        \State $y_j^{(i,k)}\sim q_j$ for remaining nodes on this continuation
    \EndFor
\EndFor

\State \Return $\mathcal T$
\end{algorithmic}
\end{algorithm}

\clearpage
\begingroup
\setlength{\parskip}{2pt}
\section{Multi-Candidate Verification}
\label{app:sjdpac-verification}

The overall verification procedure \textbf{follows the verification procedure
used in SJD-PAC.} The detailed steps are as follows:

\textbf{Candidate order and proposal probabilities.}
Given a verified prefix \(h\), let \(p(x)=p_\theta(x\mid h)\) be the target
distribution over the next token and \(q(x)\) the draft distribution.
SJD-PAC samples sibling candidates \(c_1,\ldots,c_K\) from \(q\) without
replacement and verifies them in the order in which they were sampled.
For candidate \(c_k\), let \(\mathcal C_{<k}=\{c_1,\ldots,c_{k-1}\}\).
Removing these tokens and renormalizing the remaining mass gives the
conditional proposal
\[
q^{(k)}(x)=
\begin{cases}
\displaystyle\frac{q(x)}{1-\sum_{y\in\mathcal C_{<k}}q(y)},
  & x\notin\mathcal C_{<k},\\[6pt]
0, & x\in\mathcal C_{<k}.
\end{cases}
\]

\textbf{Acceptance and residual resampling.}
Initialize the residual distribution as \(r_1=p\). At step \(k\), draw
\(u_k\sim\mathrm{Uniform}(0,1)\) and accept \(c_k\) if
\[
u_k\leq \min\!\left(1,\frac{r_k(c_k)}{q^{(k)}(c_k)}\right).
\]
If \(c_k\) is accepted, verification stops testing siblings at this
position and continues along the accepted branch. If \(c_k\) is rejected,
update the residual to
\[
r_{k+1}(x)=
\frac{[r_k(x)-q^{(k)}(x)]_+}
     {\sum_{v\in\mathcal V}[r_k(v)-q^{(k)}(v)]_+},
\qquad [a]_+=\max(a,0).
\]
Test the next candidate using \(r_{k+1}\) and \(q^{(k+1)}\).
If all \(K\) candidates are rejected, sample the output token from
the final residual \(r_{K+1}\).
\endgroup

\begingroup
\setlength{\parskip}{2pt}
\section{Marginal Gains from Auxiliary Nodes in SJD-PAC}
\label{app:sjdpac-marginal-gain}

We measure how much each expansion of SJD-PAC's shallow local candidate tree contributes to mean accepted length. We keep the main path fixed and set the tree depth to \(D=3\). Branching factors \(K=2,3,4\) yield auxiliary-node budgets of \(R=4,10,18\), respectively. We use \(R=0\) as the baseline with no auxiliary nodes.

Let \(\mathrm{MAT}(R)\) denote the mean number of draft tokens accepted per verification round with \(R\) auxiliary nodes. When the budget increases from \(R_1\) to \(R_2\), the gain in mean accepted length per added node is
\[
g(R_1 \to R_2) = \frac{\mathrm{MAT}(R_2)-\mathrm{MAT}(R_1)}{R_2-R_1}.
\]

\begin{table}[H]
\caption{Gain in mean accepted length per added auxiliary node in SJD-PAC. In each column heading, \(\Delta\) indicates the number of nodes added, with the change in budget \(R\) shown in parentheses.}
\label{tab:sjdpac-marginal-gain}
\centering\small
\setlength{\tabcolsep}{4pt}
\renewcommand{\arraystretch}{1.16}
\begin{tabular*}{\linewidth}{@{\extracolsep{\fill}}llccc@{}}
\toprule
\textbf{Model} & \textbf{Benchmark} & \(\Delta 4\;(0\to4)\) & \(\Delta 6\;(4\to10)\) & \(\Delta 8\;(10\to18)\) \\
\midrule
Lumina-mGPT   & PartiPrompts  & 0.02846 & 0.01092 & 0.00613 \\
Lumina-mGPT   & MS-COCO 2017  & 0.02663 & 0.01095 & 0.00693 \\
\addlinespace[2pt]
Janus-Pro-7B  & PartiPrompts  & 0.02631 & 0.01187 & 0.00560 \\
Janus-Pro-7B  & MS-COCO 2017  & 0.02460 & 0.01037 & 0.00499 \\
\bottomrule
\end{tabular*}
\end{table}

As shown in Table~\ref{tab:sjdpac-marginal-gain}, the marginal gain per auxiliary node decreases consistently as the shallow candidate tree expands. Across all four settings, the gain drops substantially from the first expansion (\(R:0\to4\)) to the last (\(R:10\to18\)). These results show that additional candidates contribute progressively less to accepted length, consistent with increasingly redundant recovery opportunities in SJD-PAC's shallow local tree.
\endgroup

\clearpage

\end{document}